%% file: main.tex
\documentclass[letterpaper]{article} 
\usepackage{aaai2027}  
\usepackage[hyphens]{url}  
\usepackage{graphicx} 
\usepackage{natbib}  
\usepackage{caption} 
\usepackage{algorithm}
\usepackage[noEnd=true,indLines=true]{algpseudocodex}

\usepackage{xcolor}

\usepackage{soul}
\setstcolor{red}

\usepackage{newfloat}
\usepackage{listings}
\DeclareCaptionStyle{ruled}{labelfont=normalfont,labelsep=colon,strut=off} 
\floatstyle{ruled}
\newfloat{listing}{tb}{lst}{}
\floatname{listing}{Listing}

\usepackage{booktabs}
\usepackage{multirow}
\usepackage{makecell}
\usepackage{amsthm}
\usepackage{amsmath}
\usepackage{amssymb}

\newtheorem{theorem}{Theorem}
\newtheorem{corollary}{Corollary}
\newtheorem{proposition}{Proposition}

\newcommand{\bs}[1]{\textbf{#1}}                
\newcommand{\sbest}[1]{\text{#1}}       
\newcommand{\sebest}[1]{\textcolor{blue}{#1}}    
\newcommand{\dtar}{d^{\mathrm{tar}}}
\newcommand{\dsrc}{d^{\mathrm{src}}}

\newcommand{\Dtar}{\mathcal{D}_{\mathrm{tar}}}
\newcommand{\Dsrc}{\mathcal{D}_{\mathrm{src}}}
\newcommand{\Mix}{d_{\mathrm{mix}}}
\newcommand{\E}{\mathbb{E}}
\newcommand{\R}{\mathbb{R}}
\newcommand{\cS}{\mathcal{S}}
\newcommand{\cA}{\mathcal{A}}
\newcommand{\cB}{\mathcal{B}}
\newcommand{\rhat}{\hat{r}}
\newcommand{\fstar}{f^{*}}

\newcommand{\Ptar}{\mathcal{P}^{\mathrm{tar}}}
\newcommand{\Psrc}{\mathcal{P}^{\mathrm{src}}}
\newcommand{\discSA}{c}
\newcommand{\discSAS}{\hat{c}}
\newcommand{\TV}[1]{(\mathcal{T}#1)}
\newcommand{\TVtar}[1]{(\mathcal{T}^{\mathrm{tar}}#1)}
\newcommand{\TVemp}[1]{\hat{\mathcal{T}}#1}
\newcommand{\piTar}{\pi^{\mathrm{tar}}}

\usepackage{xcolor}

\title{CrossDICE: Cross-Domain Offline Reinforcement Learning\\ via Stationary Distribution Correction Estimation}
\author{
    Quang Anh Pham, Tien Anh Mai, Akshat Kumar
}
\affiliations{
    School of Computing and Information Systems\\
    Singapore Management University \\

    qa.pham.2025@phdcs.smu.edu.sg, \{atmai, akshatkumar\}@smu.edu.sg
}

\begin{document}

\maketitle

 \begin{abstract}
Cross-domain offline reinforcement learning (RL) improves policy learning in a data-limited target domain by leveraging offline data from a source domain with different transition dynamics. However, directly combining data from the two domains can introduce biased Bellman updates and lead to negative transfer. 
Existing methods typically address this through reward modification, and source-data filtering, but these correction mechanisms are often designed separately from the underlying offline RL objective. %
In contrast, we propose \textbf{CrossDICE}, a principled formulation that derives reward, data corrections \textit{directly} from the target-domain offline RL objective. We first formulate CrossDICE as an optimization over state-action visitation distributions under Bellman flow constraints, then derive an equivalent dual formulation. This reformulation has several benefits (a) it allows \textit{in-sample} value-learning objective over source and target datasets; (b) it introduces \textit{closed-form} reward corrections for source-target visitation mismatch, and transition-density-ratio weights that correct source-domain Bellman backups toward their target-domain counterpart. Thus, CrossDICE derives soft corrections directly aligned with the target-domain objective, rather than decoupled penalties or hard filtering. Extensive experiments across a broad range of cross-domain benchmarks demonstrate that CrossDICE outperforms state-of-the-art methods. 

\end{abstract}

\section{Introduction}

Offline reinforcement learning (RL) learns policies from fixed datasets without requiring further interaction with the environment \citep{levine2020offline}. Its effectiveness, however, is often limited by the coverage and quality of data collected under the deployment dynamics. In many practical settings, including sim-to-real transfer, hardware degradation, and changes in payload or morphology, only a limited dataset from the deployment (\emph{target}) domain is available, while additional data may have been collected from a related (\emph{source}) domain with different transition dynamics. Cross-domain, or off-dynamics, offline RL \citep{lyu2024odrl,liu2022dara} seeks to exploit both datasets to improve target-domain policy learning.

Directly merging the two datasets is generally unreliable. For the same state-action pair, a source transition is generated by the source-domain transition kernel rather than the target-domain kernel. Its successor state can therefore induce a Bellman target that is inconsistent with the update required in the target domain. Repeatedly bootstrapping from such transitions biases value estimation, and can severely degrade the learned policy \citep{liu2024bosa,lyu2025otdf}. The central challenge is thus not merely whether source data should be reused, but how each source transition should influence target-domain value and policy learning under dynamics mismatch.

Existing methods primarily address this challenge through two mechanisms. \emph{Reward augmentation} modifies source rewards using an estimated dynamics gap, as in DARC and its offline counterpart DARA \citep{eysenbach2021darc,liu2022dara,niu2022h2o,lyu2024par}. \emph{Data filtering} instead retains only source transitions judged transferable according to value-target proximity, contrastive representations, or optimal-transport alignment \citep{xu2023vgdf,wen2024igdf,lyu2025otdf}. Although effective, these corrections are typically designed separately from the target offline RL objective. Reward penalties are attached to a chosen learning backbone, often with an additional scale to tune, while filtering rules determine which source-domain samples enter the learning objective. Hard filtering also removes source transitions entirely, even though a partially compatible transition may still provide useful supervision when assigned an appropriately reduced influence.

This raises a fundamental question: \emph{can reward correction and source-transition weighting be derived jointly from the same target-domain offline RL objective?} We answer this question from the perspective of Distribution Correction Estimation (DICE) framework \citep{nachum2019dualdice}, which builds on the occupancy-measure view of Markov decision processes \cite{manne1960linear}. DICE methods use Lagrangian duality and density ratios to transform regularized policy optimization over valid visitation distributions into tractable objectives that can be estimated from offline data. This provides a principled way to derive value learning and policy extraction directly from an occupancy-space optimization problem. This perspective has led to a growing family of offline RL methods \citep{lee2021optidice,mao2024odice, xu2025iterative}. However, standard DICE formulations for offline RL typically assume that all transitions are generated under a single transition kernel. Cross-domain offline RL violates this assumption. Thus, source-domain samples cannot be used directly to estimate target-domain Bellman backups. 

To address this mismatch within the DICE framework, we formulate a KL-regularized offline RL objective for the \textit{target} domain, subject to standard target-domain Bellman flow constraints. The benefit is that it precisely captures the target-domain problem we want to solve. However, its standard dual depends only on target-domain data, which is scarce. Our main theoretical result shows that the same objective admits an equivalent in-sample dual formulation over a mixture of the source and target datasets. The resulting dual contains two complementary corrections with distinct roles:
\begin{itemize}
\item A closed-form \textit{reward term} corrects the mismatch between the target visitation distribution and the source-target data mixture underlying the in-sample objective.
\item A \textit{transition-density-ratio} weight corrects Bellman backups computed from source-domain successors toward the corresponding target-domain backups. This also allows all the source data to be incorporated through principled soft corrections as per its compatibility with target-domain value learning.
\end{itemize}
Thus, reward modification and transition weighting follow from one visitation-distribution objective, rather than being independently designed components. 


In summary, our main contributions are as follows:
\begin{itemize}
    \item We formulate CrossDICE, a cross-domain offline RL method derived from a KL-regularized target-domain offline RL objective under Bellman flow constraints, and show that this objective admits an equivalent in-sample dual over the source and target datasets.

    \item We show that the derived formulation jointly determines a closed-form visitation-level reward correction and a transition-density-ratio weight that corrects source-domain Bellman backups toward their target-domain counterparts, allowing source data to be incorporated through principled soft corrections rather than independently designed penalties or hard filtering.

    \item  We evaluate CrossDICE through extensive experiments across diverse cross-domain offline RL benchmarks with different environments, dynamics shifts, shift intensities, and source-target dataset configurations. Experimental results demonstrate that CrossDICE consistently outperforms state-of-the-art baselines. The implementation of CrossDICE is publicly available\footnote{https://github.com/quanganh1999/CrossDICE}.

\end{itemize}

\section{Preliminaries}

\paragraph{Markov decision processes.}
We consider a Markov decision process (MDP) $\mathcal{M}=(\cS,\cA,\mathcal{P},r,\gamma,d_0)$, where $\cS$ and $\cA$ are the state and action spaces, $\mathcal{P}(\cdot|s,a)\in\Delta(\cS)$ is the transition kernel, $r:\cS\times\cA\to\R$ is the reward function, $\gamma\in[0,1)$ is the discount factor, and $d_0$ is the initial-state distribution. A stochastic policy $\pi:\cS\to\Delta(\cA)$ induces the normalized discounted state-action visitation distribution
$d_{\mathcal{P}}^{\pi}(s,a)
=(1-\gamma)\sum_{t=0}^{\infty}\gamma^t
\Pr_{\pi,\mathcal{P}}(s_t=s,a_t=a),$
where $s_0\sim d_0$, $a_t\sim\pi(\cdot|s_t)$, and $s_{t+1}\sim\mathcal{P}(\cdot|s_t,a_t)$. The standard RL objective under the visitation distribution can be defined as
$\max_{\pi}\{J_{\mathcal{P}}(\pi)\}
=
\max_{\pi}\{\E_{(s,a)\sim d_{\mathcal{P}}^{\pi}}[r(s,a)]\}$.

\paragraph{Offline RL with DICE.}
In offline RL, a policy is learned without environment interaction from a fixed dataset $\mathcal{D}=\{(s_i,a_i,r_i,s_i')\}_{i=1}^{N}$ collected by one or more behavior policies. We denote the dataset's state-action visitation distribution by $d^{\mathcal{D}}$. DICE methods \citep{nachum2020duality,sikchi2024dualrl} regularize policy optimization by an $f$-divergence from this data distribution:
$
\max_{\pi}\;
\E_{(s,a)\sim d^{\pi}}[r(s,a)]
-\alpha D_f\!\left(d^{\pi}\,\|\,d^{\mathcal{D}}\right),
\label{eq:dice-policy}
$
where $\alpha>0$, $f$-divergence  $D_f$ measures the distance between the data distribution $d^{\mathcal{D}}$ and $d^{\pi}$. The problem can be written as a linear programming formulation as follows:
\begin{align}
\max_{d\ge0}\;&
\E_{(s,a)\sim d}[r(s,a)]
-\alpha D_f\!\left(d\,\|\,d^{\mathcal{D}}\right)
\label{eq:dice-primal}\\
\text{s.t.}\;&
\sum_a d(s,a)
=(1-\gamma)d_0(s)+\gamma(\mathcal{P}_{\star}d)(s),
\quad \forall s, \notag
\end{align}
where
$
(\mathcal{P}_{\star}d)(s)
=\sum_{\bar{s},\bar{a}}
d(\bar{s},\bar{a})\,
\mathcal{P}(s|\bar{s},\bar{a})
$
is the incoming discounted transition flow to state $s$. These constraints ensure that $d$ is a valid visitation distribution \citep{manne1960linear}.

Define the state-action Bellman operator
$\TV{V}(s,a)
=r(s,a)+\gamma\E_{s'\sim\mathcal{P}(\cdot|s,a)}[V(s')]$
and the nonnegative convex conjugate
$\fstar(y)=\sup_{u\ge0}\{u y-f(u)\}$. Applying Lagrangian duality to \eqref{eq:dice-primal} yields the following unconstrained value-function objective (detailed Derivation in Appendix \ref{derivation-v-dice}):
\begin{align}
\min_{V}\;&
(1-\gamma)\E_{s\sim d_0}[V(s)] \nonumber \\
&+\alpha\E_{(s,a)\sim d^{\mathcal{D}}}
\left[
\fstar\left(
\frac{\TV{V}(s,a)-V(s)}{\alpha}
\right)
\right].
\label{eq:dice-dual}
\end{align}
The optimal solution $V^*$ of \eqref{eq:dice-dual} recovers the optimal distribution correction:
\begin{equation}
\frac{d^*(s,a)}{d^{\mathcal{D}}(s,a)}
=
\max\left\{
0,\,
(f')^{-1}\left(
\frac{\TV{V^*}(s,a)-V^*(s)}{\alpha}
\right)
\right\},
\label{eq:dice-ratio}
\end{equation}
which can be used for weighted policy extraction. 

\paragraph{Cross-domain offline RL.}
We consider a source MDP and a target MDP:
\begin{equation}
\mathcal{M}^{k}
=(\cS,\cA,\mathcal{P}^{k},r,\gamma,d_0),
\qquad
k\in\{\mathrm{src},\mathrm{tar}\},
\label{eq:cross-domain-mdps}
\end{equation}
which share all the components except the transition kernels:
$\Psrc\neq\Ptar$.
We are given a large source dataset
$\Dsrc$ generated under $\Psrc$, and a smaller target dataset
$\Dtar$ generated under $\Ptar$. Let $\dsrc(s,a)$ and
$\dtar(s,a)$ denote their state-action visitation distributions. 
The objective of cross-domain offline RL is to use both fixed datasets to learn a policy $\pi$ that maximizes the target-domain return $J_{\Ptar}(\pi)$.


\section{CrossDICE}

This section establishes our main result that the target-domain objective,
over the target data, admits an equivalent dual over
the source-target mixture, from which a closed-form reward correction and a
transition weight for source-domain Bellman backups both follow. This is in contrast to prior methods, where reward penalties and filtering rules are designed separately from the target objective. 

\subsection{From Target Offline RL to a Mixture Dual}
\label{sec:theory}

The standard offline RL with target data only is obtained as an instance of
\eqref{eq:dice-primal} by using $\dtar$ as the reference distribution
and imposing the Bellman flow constraint under $\Ptar$. We adopt the
KL divergence, as commonly done in prior DICE methods \cite{lee2021optidice, kim2022lobsdice}, because it facilitates our subsequent theoretical development while admitting a closed-form convex conjugate and distribution correction.
\begin{align}
\max_{d\ge0}\;&\E_{d}[r(s,a)] - \alpha D_{\mathrm{KL}}\big(d \,\|\, \dtar\big) \label{eq:target-primal} \\
\text{s.t.}\;&
\sum_a d(s,a)=(1-\gamma)d_0(s)+\gamma\,\Ptar_\star d(s)
\quad \forall s \notag
\end{align}
Deriving the dual of \eqref{eq:target-primal} as in \eqref{eq:dice-dual} yields an objective depending only on $\dtar$, leaving $\Dsrc$ unused, which is undesirable given the target dataset's relative scarcity. We address this next. We define next useful quantities for our key results.


\vskip 3pt
{\noindent The uniform mixture of source and target visitation distributions is: 
$\Mix(s,a) = \frac{\dsrc(s,a)+\dtar(s,a)}{2},$
which allows both source and target datasets to enter the dual. Modified reward, corrected by a log-density-ratio penalty between the mixture and the target distribution, is:
\begin{equation}
\rhat(s,a) = r(s,a) - \alpha \log\frac{\Mix(s,a)}{\dtar(s,a)},
\label{eq:rhat}
\end{equation}
and the target-domain Bellman operator using this corrected reward is:
\begin{equation}
\TVtar{V}(s,a) = \rhat(s,a) + \gamma\,\E_{s'\sim\Ptar(\cdot|s,a)}[V(s')].
\label{eq:bellman-tar}
\end{equation}}
{Using above terms, the following result (Proof in Appendix \ref{app:proof_theory1}) incorporates source data without altering the target-domain objective:
\begin{theorem}
\label{thm:dual}
The dual formulation of \eqref{eq:target-primal} is given by:
\begin{multline}
\!\min_{V}\;(1-\gamma)\,\E_{s\sim d_0}[V(s)] \\
\!+\! \alpha\,\E_{(s,a)\sim \Mix}\Big[\exp\Big(\frac{\TVtar{V}(s,a)-V(s)}{\alpha}\Big) - 1\Big]
\label{eq:mix-dual}
\end{multline}
Moreover, the optimal correction ratio can be computed as with $V^{*}$ is the optimal solution of \eqref{eq:mix-dual}:
\begin{equation}
\frac{d^{*}(s,a)}{\Mix(s,a)} = \exp\Big(\frac{\TVtar{V^{*}}(s,a)-V^{*}(s)}{\alpha}\Big).
\label{eq:ratio-opt}
\end{equation}
\end{theorem}}


\paragraph{Corrected reward interpretation} Beyond establishing the equivalent mixture-based objective, the correction in \eqref{eq:rhat} has a clear interpretation in terms of the relative source and target visitation densities. For the equal mixture $\Mix=(\dsrc+\dtar)/2$, the reward correction can be written, whenever $\dtar(s,a)>0$, as:
$\rhat(s,a)-r(s,a)
=
-\alpha
\log
(
\frac{1}{2}
[
1+\frac{\dsrc(s,a)}{\dtar(s,a)}
]
).$

It therefore favors state-action pairs that are more prevalent in the
target data and penalizes source-dominated pairs. The correction also preserves the support restriction imposed by
$D_{\rm KL}(d\|\dtar)$; further properties are discussed in Appendix~\ref{app:reward}.

\paragraph{Policy extraction} Beyond defining the corrected value-learning objective, the dual formulation also provides a direct rule for recovering the optimal policy. In particular, the density ratio in \eqref{eq:ratio-opt} reweights the mixture distribution $\Mix$ into the optimal visitation distribution $d^{*}$, leading naturally to weighted behavior cloning. We first define the following.

Let $V^*$ denote the optimal solution of~\eqref{eq:mix-dual}; $d^{*}$ be optimal solution of~\eqref{eq:target-primal}. Define $Q^{*}(s,a)=\TVtar{V^{*}}(s,a)$, and weights $w^*$ as:
$w^{*}(s,a)
=
\exp
\left(
\frac{Q^{*}(s,a)-V^{*}(s)}{\alpha}
\right)$

\begin{corollary}[Advantage-weighted policy extraction]
\label{cor:awr}
Define the policy induced by
$d^{*}$ as:
$
\pi^{*}(a|s)
=
\frac{d^{*}(s,a)}{d^{*}(s)}, d^{*}(s)=\sum_{\bar a}d^{*}(s,\bar a),
$
for every state satisfying $d^{*}(s)>0$. When optimized over all
stochastic policies, every maximizer of
\begin{equation}
\max_{\pi}\;
\E_{(s,a)\sim\Mix}
\left[
w^{*}(s,a)\log\pi(a|s)
\right]
\label{eq:extract}
\end{equation}
coincides with $\pi^{*}$ on every state visited by $d^{*}$. 
\end{corollary}


We also note as
$w^{*}(s,a)$ is exponential in the advantage-like quantity
$Q^{*}(s,a)-V^{*}(s)$, \eqref{eq:extract} is an
advantage-weighted regression (AWR) objective
\citep{peng2019awr,nair2020awac}.To see this, note that
$\Mix(s,a)w^{*}(s,a)=d^{*}(s,a)$. Therefore, the policy-extraction
objective can be equivalently written as
\[
\E_{(s,a)\sim\Mix}
\left[
w^{*}(s,a)\log\pi(a|s)
\right]
=
\E_{(s,a)\sim d^{*}}
\left[
\log\pi(a|s)
\right].
\]
Its maximizer consequently matches the conditional action distribution
induced by $d^{*}$ at every state with positive visitation mass.

Together, Theorem~\ref{thm:dual} and
Corollary~\ref{cor:awr} show that the original target-domain objective
admits both a reward-corrected value-learning objective under the
balanced source-target mixture, and a corresponding advantage-weighted
policy-extraction rule. Unlike a separately introduced dynamics-gap
reward penalty with an additional scale to tune \citep{liu2022dara}, the form
and scale of the corrected reward in \eqref{eq:rhat} follow directly
from the target-domain objective.

\subsection{Estimating the Dual from Mixture Dataset}
\label{sec:estimation}

The expectation under $\Mix$ in \eqref{eq:mix-dual} can be estimated
by sampling equally sized mini-batches from $\Dsrc$ and $\Dtar$.
Moreover, the corrected reward $\rhat$ requires only the state-action
density ratio $\Mix/\dtar$. The remaining challenge is evaluating the
target-domain Bellman operator~\eqref{eq:bellman-tar} on source transitions. For a transition
$(s,a,r,s')$ drawn from $\Dsrc$, the observed successor follows
$s'\sim\Psrc(\cdot|s,a)$, whereas $\TVtar{V}(s,a)$ requires an
expectation under $\Ptar(\cdot|s,a)$. Our key contribution below is to resolve this without learning $\Ptar(\cdot|s,a)$, by expressing the unknown ratio $\Ptar/\Psrc$ through ratios of observable data distributions estimable by two learnable discriminators.

\paragraph{Importance weights based reformulation}A direct approach would be to learn a target-domain transition model
$\widehat{\Ptar}(\cdot|s,a)$. However, accurately estimating such a
model may require substantially more target-domain data than
available in our setting. We instead derive \textit{importance-weighted} sample
transfer~\citep{tirinzoni2018iwt,niu2022h2o} for our setting. Let importance weight $w(s, a, s')$ be the ratio: $w(s, a, s') = \frac{\Ptar(s'|s,a)}
     {\Psrc(s'|s,a)}.$

The transition weight converts expectations under the source dynamics
into expectations under the target dynamics, which is what the Bellman operator~\eqref{eq:bellman-tar} requires:
\begin{equation}
\!\!\!\E_{s'\sim\Psrc(\cdot|s,a)}\!\!
\left[
w(s,a,s')V(s')\!
\right]
\!=\!
\E_{s'\sim\Ptar(\cdot|s,a)}\!\!
\left[
V(s')\!
\right]
\label{eq:change-transition-measure}
\end{equation}
Consequently, the target-domain Bellman operator can be estimated from
either domain:
\begin{align}
&\TVtar{V}(s,a)
=
\rhat(s,a)
+
\gamma
\E_{s'\sim\Ptar(\cdot|s,a)}
[V(s')]
\notag\\
&=
\rhat(s,a)
+
\gamma
\E_{s'\sim\Psrc(\cdot|s,a)}
\left[
w(s,a,s')V(s')
\right]
\label{eq:backup}
\end{align}
For target-domain transitions, the observed successor already follows
$\Ptar$, thus no transition correction is required. For source-domain
transitions, $w(s, a, s')$ corrects the successor distribution
toward the target dynamics. 

The transition weights offer a continuous alternative to hard source-data
filtering \citep{xu2023vgdf,lyu2025otdf}. Source successors unlikely under the
target dynamics receive small weights, while those more likely under target
than source dynamics may receive weights above one. Source transitions
therefore contribute in proportion to their target-kernel likelihood rather
than being retained or discarded outright, avoiding the task-specific
filtering threshold required by prior approaches.


\paragraph{Estimating the density ratios.}
Although the conditional transition kernels are unknown, the ratio $\frac{\Ptar(s'|s,a)}
     {\Psrc(s'|s,a)}$ can be expressed using ratios of observable
data distributions. Define the joint transition distribution in each
domain as
\begin{equation}
d^{k}(s,a,s')
=
d^{k}(s,a)\mathcal{P}^{k}(s'|s,a),
\;\;\;
k\in\{\mathrm{src},\mathrm{tar}\}.
\label{eq:joint-transition-distribution}
\end{equation}
On the common support of the two data distributions, the conditional
transition-density ratio satisfies
\begin{equation}
\frac{\Ptar(s'|s,a)}
     {\Psrc(s'|s,a)}
=
\frac{\dtar(s,a,s')}
     {\dsrc(s,a,s')}
\frac{\dsrc(s,a)}
     {\dtar(s,a)}.
\label{eq:ratio}
\end{equation}

We estimate the two density ratios on the right-hand side of \eqref{eq:ratio} using binary domain classification \citep{eysenbach2021darc}.
Specifically, we train a state-action discriminator $\discSA: \cS\times\cA\rightarrow(0,1)$  and
a transition discriminator $\discSAS: \cS\times\cA\times\cS\rightarrow(0,1)$ using GAN objectives \cite{goodfellow2014generative}:
\begin{align}        
&\!\!\!\!\max_{\discSA} \mathbb{E}_{\dtar}\left[\log \discSA(s,a) \right] + \mathbb{E}_{\dsrc}\left[\log (1-\discSA(s,a)) \right] \label{eq:dis-train-sa} \\
&\!\!\!\!\max_{\discSAS} \mathbb{E}_{\dtar}\left[\log \discSAS(s,a,s') \right] + \mathbb{E}_{\dsrc}\left[\log (1-\discSAS(s,a,s')) \right] \label{eq:dis-train-sas}
\end{align}
the optimal discriminators of these objectives
have the following closed forms: 
$ \discSA^*(s,a) = \frac{\dtar(s,a)}{\dtar(s,a)+\dsrc(s,a)}$, and
$\discSAS^*(s,a,s') = \frac{\dtar(s,a,s')}{\dtar(s,a,s')+\dsrc(s,a,s')}$
These expressions result in the transition weight as:
\begin{align}
w(s,a,s') =   \frac{\discSAS^*(s,a,s')}{1-\discSAS^*(s,a,s')} \frac{1-\discSA^*(s,a)}{\discSA^*(s,a)} \label{eq:weight}
\end{align}
The state-action discriminator also provides the density ratio required
by the corrected reward as below:
\[
\frac{\Mix(s,a)}{\dtar(s,a)}
=
\frac{\dsrc(s,a)+\dtar(s,a)}{2\dtar(s,a)}
=
\frac{1}{2\discSA^*(s,a)}
\]
Therefore, the corrected reward in \eqref{eq:rhat} can be expressed as:
\begin{equation}
\rhat(s,a)
=
r(s,a)
-
\alpha
\log
\frac{1}{2\discSA^*(s,a)}
\label{eq:rhat-est}
\end{equation}

\subsection{Practical Implementation}
\label{sec:practical}

A direct implementation presents three challenges. \textbf{First}, sample-based evaluation of \eqref{eq:mix-dual} differentiates through both $V(s)$
and $V(s')$, which can be unstable under function approximation
\citep{mao2024odice}. \textbf{Second}, its exponential conjugate can produce
large gradients and requires careful temperature tuning
\citep{garg2023xql,sikchi2024dualrl}. \textbf{Third}, AWR policy-extraction objective in Corollary~\ref{cor:awr} regularizes the policy toward the source-target mixture behavior, potentially retaining source-domain actions that are poorly supported under the target dynamics (See Appendix \ref{app:awr_reg} for discussion of how AWR does policy regularization).

We address these challenges through three coupled updates. \textbf{We also provide additional analysis of our practical implementation in Appendix~\ref{app:practical_approximations}.}
 
\paragraph{Semi-gradient dual optimization.}
To address the first challenge, we introduce an auxiliary critic $Q$ and use the following importance-weighted semi-gradient regression:
\begin{multline}
\min_{Q}\;
\E_{(s,a,s')\sim\Dtar}
[
\big(\TVemp{V}(s,a,s')-Q(s,a)\big)^2
]
\\
+\E_{(s,a,s')\sim\Dsrc}
[
w(s,a,s')
\big(\TVemp{V}(s,a,s')-Q(s,a)\big)^2
],
\label{eq:qloss}
\end{multline}
where
$\TVemp{V}(s,a,s')=\rhat(s,a)+\gamma V(s')$. We have the following result: 

\begin{proposition}[Recovery of the target Bellman operator]
\label{prop:q-consistency}
For a fixed $V$ and  $w(s,a,s')
=\frac{\Ptar(s'|s,a)} {\Psrc(s'|s,a)}$, the population
minimizer of \eqref{eq:qloss} satisfies $
Q^{*}(s,a)
= \TVtar{V}(s,a)$
\end{proposition}
Proposition~\ref{prop:q-consistency} (Proof in Appendix \ref{app:proof-q-consistency}) shows that the optimal critic recovers
the target-domain Bellman backup. We
can therefore replace $\TVtar{V}$ inside the conjugate with $Q$ and
update $V$ while holding $Q$ fixed. The conjugate then depends on
$Q(s,a)-V(s)$ rather than
$\rhat(s,a)+\gamma V(s')-V(s)$, avoiding differentiation through the
next-state value:
\begin{multline}
\min_{V}\;
(1-\gamma)\E_{s\sim d_{\mathrm{mix}}^{S}}[V(s)]
\\
+
\alpha
\E_{(s,a)\sim\Mix}
\left[
\exp
\left(
\frac{Q(s,a)-V(s)}{\alpha}
\right)
-
1
\right].
\label{eq:vloss}
\end{multline}

In the first term of \eqref{eq:vloss}, we replace the initial-state
distribution $d_0$ in the exact dual with the mixture state marginal $d_{\mathrm{mix}}^{S}$. Offline datasets may contain only a limited number of distinct initial states, making estimation from $d_0$ prone to overfitting and high variance. Using $d_{\mathrm{mix}}^{S}$ treats every state observed in the source-target mixture as a surrogate initial state, increasing state coverage and improving optimization
stability \citep{Kostrikov2020Imitation,mao2024odice}.

\paragraph{Stable value learning via implicit maximization.}
Although \eqref{eq:vloss} avoids true-gradient optimization, its
exponential term can still produce unstable gradients. To derive a
more stable value-learning objective, we first characterize the
fixed-critic solution of \eqref{eq:vloss}.

Define the conditional action distribution induced by the mixture
visitation distribution as
$\mu_{\mathrm{mix}}(a|s)
=\frac{\Mix(s,a)}
     {\sum_a\Mix(s,a)}
=
\frac{\Mix(s,a)}
     {d_{\mathrm{mix}}^{S}(s)},$

\begin{proposition}
\label{prop:softv}
Fix a critic $Q$ and let $\alpha>0$. For every state satisfying
$d_{\mathrm{mix}}^{S}(s)>0$, the statewise contribution to
\eqref{eq:vloss} is strictly convex in $V$ and has the unique minimizer
\begin{align}
V_{\alpha}^{*}(s)
={}&
\alpha
\log
\E_{a\sim\mu_{\mathrm{mix}}(\cdot|s)}
\left[
\exp
\left(
\frac{Q(s,a)}{\alpha}
\right)
\right]
\notag\\
& -
\alpha\log(1-\gamma).\nonumber
\end{align}
and $\lim_{\alpha\rightarrow0}
V_{\alpha}^{*}(s)
=
\max_{a\in
\operatorname{supp}\mu_{\mathrm{mix}}(\cdot|s)}
Q(s,a)$
\end{proposition}


Proposition~\ref{prop:softv}  (Proof in Appendix \ref{app:proof-softv}) indicates that \eqref{eq:vloss} can be viewed as an implicit maximizer that estimates the maximum over $Q$ values of in-distribution samples. We can thus use other implicit maximizers \citep{xu2023sql,sikchi2024dualrl} to deal with the instability of \eqref{eq:vloss}. In our implementation, we choose the expectile regression of IQL \citep{kostrikov2022iql} with the following objective:
\begin{equation}
\min_{V}\;\E_{(s,a)\sim\Mix}\Big[L_2^{\tau}\!\big(Q(s,a)-V(s)\big)\Big],
\label{eq:vlambda}
\end{equation}
where $L_2^{\tau}(u)=|\tau-\mathbf{1}\{u<0\}|\,u^{2}$ is the expectile loss with $\tau\in(0,1)$. When $\tau\rightarrow1$, the optimal solution $V^{*}$ of \eqref{eq:vlambda} also approaches the in-sample maximum of $Q$ values, i.e., $\lim_{\tau\rightarrow1}V^{*}(s) = \max_{a\in\mathrm{supp}\,\mu_{\mathrm{mix}}(\cdot\mid s)}Q(s,a)$ \cite{kostrikov2022iql}. Choosing IQL's expectile regression also provides a consistent backbone for comparison with prior cross-domain offline RL methods, many of which are implemented using IQL.

\paragraph{Policy extraction with target-behavior regularization.}
To deal with the third challenge, we encourage target-consistent actions by augmenting AWR with target-behavior regularization:
\begin{align}
\max_{\pi}\;
&\E_{(s,a)\sim\Dsrc\cup\Dtar}
\big[
\exp\left(
\frac{Q(s,a)-V(s)}{\alpha}
\right)
\log\pi(a|s)
\big] \nonumber
\\
&+\beta\E_{\substack{s\sim \Dsrc\cup\Dtar, a^{\mathrm{tar}}\sim\piTar(\cdot|s)}}
\left[
\log\pi(a^{\mathrm{tar}}|s)
\right]
\label{eq:actor}
\end{align}
where $\beta>0$ controls the regularization strength, and $\piTar$ is a target-domain behavior model trained exclusively on $\Dtar$. For a target-domain sample, the regularization term uses the observed dataset
action directly. For a source state, where no corresponding
target-domain action is observed, $a^{\mathrm{tar}}$ is sampled from
$\piTar(\cdot|s)$. 

To model the target-domain behavior policy $\piTar$, we use conditional
flow matching \citep{lipman2023flow}. Specifically, we leverage the following flow-matching loss:
\begin{equation}
\mathcal{L}_{\mathrm{Flow}}(\theta)
=
\mathbb{E}_{\substack{(s,a-x^{1})\sim\Dtar,\\ x^{0}\sim\mathcal{N}(0,I_{\dim(\cA)}),\\ t\sim\mathrm{Unif}([0,1])}}
[
\|
v_{\theta}(t,s,x^{t})-(x^{1}-x^{0})
\|_{2}^{2}
]\label{eq:flow_loss}
\end{equation}
where $x^{t} \leftarrow (1-t)x^{0} + tx^{1}$ is the linear interpolation, and $v_\theta(t,s,x)$ is a state- and time-conditioned vector field
parameterized by $\theta$, and $\mathcal{N}(0,I_{\dim(\cA)})$ denotes the standard Gaussian distribution over the Euclidean action space. We can generate target actions $a^{\mathrm{tar}}$ by solving an ordinary
differential equation (ODE) defined by $v_{\theta}$. We use the Euler method to approximate the ODE with a small number of integration steps, following its successful use in offline RL by \citep{park2025fql}. We present a pseudocode of CrossDICE with the Euler method in Algorithm~\ref{alg:crossdice}. 

\begin{algorithm}[t]
\caption{CrossDICE}
\label{alg:crossdice}
\begin{algorithmic}[1]

\Function{$\mu_{\theta}$}{$s$}
    \State $z\sim\mathcal{N}(0,I_{\dim(\cA)})$
    \For{$t=0,1,\ldots,M-1$}
        \State $z \gets z + v_{\theta}(t/M,s,z)/M$\Comment{\textcolor{black}{Euler method}}
    \EndFor
    \State \Return $z$
\EndFunction

\State \textbf{Input:} datasets $\Dsrc$, $\Dtar$; coefficients
$\alpha$, $\tau$, $\beta$, $M$.

\State Initialize $V_{\psi}$, $Q_{\phi}$, $\pi_{\omega}$, $\piTar_{\theta}$, $\discSA_{\xi}$, and $\discSAS_{\zeta}$.
\State Define $a^{\mathrm{tar}}\sim \piTar_{\theta}(.|s)  \Leftrightarrow a^{\mathrm{tar}}\gets\mu_{\theta}(s)$
\State Train discriminators $\discSA_{\xi}$, and $\discSAS_{\zeta}$  via \eqref{eq:dis-train-sa}-\eqref{eq:dis-train-sas}
\For{each gradient step}
  \State Sample mini-batches $\cB_{\mathrm{src}}\sim\Dsrc$, $\cB_{\mathrm{tar}}\sim\Dtar$. 
  \State Use $\discSA_{\xi}$, $\discSAS_{\zeta}$ to compute $\rhat(s,a)$ on $\cB=\cB_{\mathrm{src}}\cup\cB_{\mathrm{tar}}$ by \eqref{eq:rhat-est} and $w(s,a,s')$ on $\cB_{\mathrm{src}}$ by \eqref{eq:weight}  
    \State Update $V_{\psi}$ on $\cB$ by \eqref{eq:vlambda} with $Q_{\phi}$
    \State Update $Q_{\phi}$ on $\cB$ by \eqref{eq:qloss} with $\rhat$, $w$, and $V_{\psi}$    
    \State Update $\theta$ to minimize \eqref{eq:flow_loss} using  $\cB_{\mathrm{tar}}$\Comment{Train vector field  $v_{\theta}$ in flow policy $\piTar_{\theta}$}
    \State Update $\pi_{\omega}$ on $\cB$ with $V_{\psi}$, $Q_{\phi}$, and $\piTar_{\theta}$        
\EndFor
\Return $\pi_{\omega}$ 
\end{algorithmic}
\end{algorithm}

\section{Experiments}
\label{sec:experiments}

We evaluate CrossDICE on cross-domain offline RL benchmarks with
different dynamics shifts, source-target dataset qualities, and shift
magnitudes. Our experiments are designed to answer key questions:
(\textbf{Q1})~Does CrossDICE outperform strong cross-domain offline RL baselines
under scarce target-domain data and diverse source-target dataset
qualities? (\textbf{Q2})~Does CrossDICE remain effective when the type and
magnitude of the dynamics shift vary? (\textbf{Q3})What are the effects of the proposed components on CrossDICE's performance? We
also provide implementation details and additional experiments in the Appendices \ref{app:algo_details}-\ref{app:add_res}

\subsection{Main Results}
\label{sec:main-results}

\begin{table*}[ht]
\centering
\caption{\textbf{Performance comparison on Gravity Shift tasks.} Abbrev.: Half=HalfCheetah, Hopp=Hopper, Walk=Walker2d, Ant=Ant; m=medium, mr=medium-replay, me=medium-expert, e=expert. Source/Target denote the source- and target-domain datasets. All scores are normalized and averaged over 5 seeds (mean$\pm$std); the best result in each row is shown in \textbf{bold}.}
\label{tab:gravity_shift}
\resizebox{0.7\textwidth}{!}{%
\begin{tabular}{ll|ccccccc|c}
\toprule
Source & Target & IQL & DARA & BOSA & SRPO & IGDF & OTDF & MOBODY & CrossDICE \\
\midrule
Half-m  & m   & 39.6$\pm$3.3 & 41.2$\pm$3.9 & 38.9$\pm$4.0 & 36.9$\pm$4.5 & 36.6$\pm$5.5 & 40.7$\pm$7.7 & \textbf{47.2$\pm$1.2} & 40.2$\pm$3.2 \\
Half-m  & me  & 39.6$\pm$3.7 & \textbf{40.7$\pm$2.8} & 40.4$\pm$3.0 & \textbf{40.7$\pm$2.3} & 38.7$\pm$6.2 & 28.6$\pm$3.2 & 29.5$\pm$7.2 & 36.5$\pm$1.0 \\
Half-m  & e   & \textbf{42.4$\pm$3.8} & 39.8$\pm$4.4 & 40.5$\pm$3.9 & 39.4$\pm$1.6 & 39.6$\pm$4.6 & 36.1$\pm$5.3 & 23.7$\pm$6.8 & 41.1$\pm$1.9 \\
Half-mr & m   & 20.1$\pm$5.0 & 17.6$\pm$6.2 & 20.0$\pm$4.9 & 17.5$\pm$5.2 & 14.4$\pm$2.2 & 21.5$\pm$6.5 & 5.6$\pm$1.8  & \textbf{31.9$\pm$2.1} \\
Half-mr & me  & 17.2$\pm$1.6 & 20.2$\pm$5.2 & 16.7$\pm$4.2 & 16.3$\pm$1.7 & 10.0$\pm$2.5 & 14.7$\pm$4.1 & 12.1$\pm$1.2 & \textbf{27.6$\pm$1.6} \\
Half-mr & e   & 20.7$\pm$5.5 & 22.4$\pm$1.7 & 15.4$\pm$4.2 & 23.1$\pm$4.0 & 15.3$\pm$3.7 & 11.4$\pm$1.9 & 3.7$\pm$1.3  & \textbf{29.4$\pm$1.3} \\
Half-me & m   & 38.6$\pm$6.0 & 37.8$\pm$3.3 & 41.8$\pm$5.1 & \textbf{42.5$\pm$2.3} & 37.7$\pm$7.3 & 39.5$\pm$3.5 & 26.6$\pm$7.3 & 35.3$\pm$4.7 \\
Half-me & me  & 39.6$\pm$3.0 & 39.4$\pm$4.4 & 38.7$\pm$3.7 & \textbf{43.3$\pm$2.7} & 40.7$\pm$3.2 & 32.4$\pm$5.5 & 17.6$\pm$5.8 & 31.3$\pm$3.2 \\
Half-me & e   & 43.4$\pm$0.9 & \textbf{45.3$\pm$1.3} & 39.9$\pm$2.7 & 43.3$\pm$3.0 & 41.1$\pm$4.1 & 26.5$\pm$9.1 & 19.0$\pm$7.6 & 29.7$\pm$6.8 \\
\midrule
Hopp-m  & m   & 11.2$\pm$1.1 & 17.3$\pm$3.8  & 15.2$\pm$3.3 & 12.4$\pm$1.0 & 15.3$\pm$3.5 & 32.4$\pm$8.0  & 33.6$\pm$6.7 & \textbf{79.2$\pm$2.2} \\
Hopp-m  & me  & 14.7$\pm$3.6 & 15.4$\pm$2.5  & 21.1$\pm$9.3 & 14.2$\pm$1.8 & 15.1$\pm$3.6 & 24.2$\pm$3.6  & 38.1$\pm$4.9 & \textbf{84.5$\pm$4.6} \\
Hopp-m  & e   & 12.5$\pm$1.6 & 19.3$\pm$10.5 & 12.7$\pm$1.7 & 11.8$\pm$0.9 & 14.8$\pm$4.0 & 33.7$\pm$7.8  & 50.2$\pm$7.3 & \textbf{57.2$\pm$14.4} \\
Hopp-mr & m   & 13.9$\pm$2.9 & 10.7$\pm$4.3  & 3.3$\pm$1.9  & 14.0$\pm$2.6 & 15.3$\pm$4.4 & 31.1$\pm$13.4 & 19.4$\pm$7.7 & \textbf{76.1$\pm$5.0} \\
Hopp-mr & me  & 13.3$\pm$6.3 & 12.5$\pm$5.6  & 4.6$\pm$1.7  & 14.4$\pm$4.2 & 15.4$\pm$5.5 & 24.2$\pm$6.1  & 24.7$\pm$2.2 & \textbf{89.1$\pm$11.1} \\
Hopp-mr & e   & 11.0$\pm$2.6 & 14.3$\pm$6.0  & 3.2$\pm$0.8  & 16.4$\pm$5.0 & 16.1$\pm$4.0 & 31.0$\pm$9.8  & 30.6$\pm$8.8 & \textbf{48.4$\pm$6.8} \\
Hopp-me & m   & 19.1$\pm$6.6 & 18.5$\pm$12.3 & 15.9$\pm$5.9 & 19.7$\pm$8.5 & 22.3$\pm$5.4 & 26.4$\pm$10.1 & 31.7$\pm$9.4 & \textbf{70.1$\pm$8.2} \\
Hopp-me & me  & 16.8$\pm$2.7 & 16.0$\pm$6.1  & 17.3$\pm$2.5 & 15.8$\pm$3.3 & 16.6$\pm$7.7 & 28.3$\pm$6.7  & 37.1$\pm$9.5 & \textbf{83.9$\pm$5.0} \\
Hopp-me & e   & 20.9$\pm$4.1 & 23.9$\pm$14.8 & 23.2$\pm$7.9 & 21.4$\pm$1.9 & 26.0$\pm$9.2 & 44.9$\pm$10.6 & 24.1$\pm$9.8 & \textbf{54.6$\pm$2.7} \\
\midrule
Walk-m  & m   & 28.1$\pm$12.9 & 28.4$\pm$13.7 & 38.0$\pm$11.2 & 21.4$\pm$7.0 & 22.1$\pm$8.4  & 36.6$\pm$2.3 & \textbf{43.6$\pm$2.3} & 42.8$\pm$9.1 \\
Walk-m  & me  & 35.7$\pm$4.7  & 30.7$\pm$9.7  & 40.9$\pm$7.2  & 34.0$\pm$9.9 & 35.4$\pm$9.1  & 44.8$\pm$7.5 & \textbf{48.4$\pm$4.2} & 43.8$\pm$4.6 \\
Walk-m  & e   & 37.3$\pm$8.0  & 36.0$\pm$7.0  & 41.3$\pm$8.6  & 39.5$\pm$3.8 & 36.2$\pm$13.6 & 44.0$\pm$4.0 & 52.2$\pm$2.5 & \textbf{64.9$\pm$2.0} \\
Walk-mr & m   & 14.6$\pm$2.5  & 14.1$\pm$6.1  & 7.6$\pm$5.8   & 17.9$\pm$3.8 & 11.6$\pm$4.6  & 32.7$\pm$7.0 & 37.7$\pm$4.6 & \textbf{48.5$\pm$5.9} \\
Walk-mr & me  & 15.3$\pm$1.9  & 15.9$\pm$5.8  & 4.8$\pm$5.8   & 15.3$\pm$4.5 & 13.9$\pm$6.5  & \textbf{31.6$\pm$6.1} & 27.6$\pm$6.3 & 23.9$\pm$3.9 \\
Walk-mr & e   & 15.8$\pm$7.2  & 15.7$\pm$4.5  & 7.1$\pm$4.6   & 13.7$\pm$8.1 & 15.2$\pm$5.3  & 31.3$\pm$5.3 & \textbf{41.5$\pm$4.9} & 26.4$\pm$3.0 \\
Walk-me & m   & 39.9$\pm$13.1 & 41.6$\pm$13.0 & 32.3$\pm$7.2  & 46.4$\pm$3.5 & 33.8$\pm$3.1  & 30.2$\pm$9.8 & 33.8$\pm$5.6 & \textbf{55.6$\pm$9.1} \\
Walk-me & me  & 49.1$\pm$6.9  & 45.8$\pm$9.4  & 40.1$\pm$4.5  & 36.4$\pm$3.4 & 44.7$\pm$2.9  & 53.3$\pm$7.1 & \textbf{59.2$\pm$8.2} & 51.7$\pm$3.2 \\
Walk-me & e   & 40.4$\pm$11.9 & 56.4$\pm$3.5  & 43.7$\pm$4.4  & 45.8$\pm$8.0 & 45.3$\pm$10.4 & \textbf{61.1$\pm$3.4} & 59.4$\pm$4.3 & 58.3$\pm$3.9 \\
\midrule
Ant-m   & m   & 10.2$\pm$1.8 & 9.4$\pm$0.9  & 12.4$\pm$2.0 & 11.7$\pm$1.0 & 11.3$\pm$1.3 & 45.1$\pm$12.4 & 37.4$\pm$2.8 & \textbf{69.7$\pm$2.3} \\
Ant-m   & me  & 9.4$\pm$1.2  & 10.0$\pm$0.9 & 11.6$\pm$1.3 & 10.2$\pm$1.2 & 9.4$\pm$1.4  & 33.9$\pm$5.4  & 13.4$\pm$0.5 & \textbf{57.2$\pm$7.3} \\
Ant-m   & e   & 10.2$\pm$0.3 & 9.8$\pm$0.6  & 11.8$\pm$0.4 & 9.5$\pm$0.6  & 9.7$\pm$1.6  & 33.2$\pm$9.0  & 17.0$\pm$4.8 & \textbf{59.5$\pm$7.6} \\
Ant-mr  & m   & 18.9$\pm$2.6 & 21.7$\pm$2.1 & 13.9$\pm$1.5 & 18.7$\pm$1.7 & 19.6$\pm$1.0 & 29.6$\pm$10.7 & 22.2$\pm$2.9 & \textbf{60.2$\pm$7.4} \\
Ant-mr  & me  & 19.1$\pm$3.0 & 18.3$\pm$2.1 & 15.9$\pm$2.7 & 18.7$\pm$1.8 & 20.3$\pm$1.6 & 25.4$\pm$2.1  & 21.1$\pm$3.2 & \textbf{41.6$\pm$3.3} \\
Ant-mr  & e   & 18.5$\pm$0.9 & 20.0$\pm$1.3 & 14.5$\pm$1.7 & 19.9$\pm$2.1 & 18.8$\pm$2.1 & 24.5$\pm$2.8  & 22.7$\pm$4.3 & \textbf{59.8$\pm$2.1} \\
Ant-me  & m   & 9.8$\pm$2.4  & 8.1$\pm$1.8  & 8.1$\pm$3.0  & 8.4$\pm$2.1  & 8.9$\pm$1.5  & 18.6$\pm$11.9 & 26.0$\pm$9.1 & \textbf{59.7$\pm$5.3} \\
Ant-me  & me  & 9.0$\pm$0.8  & 6.4$\pm$1.4  & 6.2$\pm$1.5  & 6.1$\pm$3.5  & 7.2$\pm$2.9  & 34.0$\pm$9.4  & 11.3$\pm$1.0 & \textbf{47.7$\pm$4.7} \\
Ant-me  & e   & 9.1$\pm$2.6  & 10.4$\pm$2.9 & 4.2$\pm$3.9  & 8.8$\pm$1.0  & 9.2$\pm$1.5  & 23.2$\pm$2.9  & 11.7$\pm$4.6 & \textbf{55.9$\pm$3.4} \\
\midrule
Total  & & 825.0 & 851.0 & 763.2 & 825.5 & 803.6 & 1160.7 & 1060.8 & \textbf{1873.3} \\
\bottomrule
\end{tabular}%
}
\end{table*}

\paragraph{Experimental Setup.}
To answer the question (\textbf{Q1}), we evaluate CrossDICE on four MuJoCo
continuous-control environments: HalfCheetah, Hopper, Walker2d, and
Ant. We consider two types of dynamics mismatch. The
\emph{gravity shift} modifies the magnitude of the gravitational
acceleration in the target environment, while the
\emph{kinematic shift} restricts the rotation ranges of selected
joints and thereby changes the feasible motion patterns of the agent.

We use the D4RL\texttt{-v2} datasets
\citep{fu2020d4rl} from the original environments as the source-domain
data. The source datasets cover three quality levels: medium,
medium-replay, and medium-expert. For the target domain, we use the
datasets released with the OTDF benchmark
\citep{lyu2025otdf}. Each target dataset contains only five
trajectories, corresponding to $\sim$5K transitions, and
covers medium, medium-expert, or expert quality. Combining four
environments, three source qualities, and three target qualities
produces 36 evaluation settings for each dynamics-shift type.
Detailed environment modifications and dataset statistics are in Appendix~\ref{app:exp_setup}.

\paragraph{Baselines.}


We compare against mixed-data IQL and representative cross-domain
offline RL methods spanning reward correction, support regularization,
data filtering, optimal transport, and model-based augmentation:
DARA, BOSA, SRPO, IGDF, OTDF, and MOBODY
\citep{kostrikov2022iql,liu2022dara,liu2024bosa,xue2023srpo,wen2024igdf,lyu2025otdf,guo2026mobody}.

We evaluate each learned policy in the target environment using the \textit{normalized score} = $100*\frac{R-R_r}{R_e-R_r}$ \cite{lyu2025otdf} where $R$ is the return acquired by the policy in target domain, $R_r$ and $R_e$ are the returns obtained by running the random and expert policy, respectively. For all baselines except MOBODY, we report the results
directly from \citet{lyu2025otdf}, where each method was implemented
with hyperparameter tuning. Since MOBODY was not included in that
evaluation, we run it separately and tune it using the
recommended hyperparameter settings and search ranges provided in its
paper~\citep{guo2026mobody}. Tables~\ref{tab:gravity_shift} reports
normalized target-domain scores for the gravity-shift
benchmarks, respectively, with each result presented as the mean and
standard deviation over five random seeds. Due to space constraints, the complete kinematic-shift results are deferred to Appendix~\ref{app:add_res}.
\paragraph{Performance Comparison on Gravity-Shift Tasks.}
As shown in Table~\ref{tab:gravity_shift}, CrossDICE achieves the
highest normalized score in 24 out of 36 settings. In aggregate,
CrossDICE obtains a total score of 1873.3, outperforming the strongest
baseline, OTDF, with a total score of 1160.7, by 61.4\%. It also
substantially improves over IQL trained directly on the mixed dataset,
which obtains a total score of 825.0. The gains are particularly pronounced on Hopper and Ant, where CrossDICE achieves the best score in all nine source-target dataset
configurations for each environment. CrossDICE also performs strongly
with medium-replay source data, delivering substantial improvements
across multiple HalfCheetah, Hopper, and Ant settings. Overall, the gravity results demonstrate
that CrossDICE provides substantial improvements under
dynamics mismatches.

\subsection{Performance under Varying Shift Levels}
\label{sec:varying-shift}
\begin{table*}[t]
\centering
\caption{\textbf{Performance of CrossDICE and baselines on MuJoCo tasks under medium-level offline datasets with dynamics shifts in gravity and friction (levels 0.1, 0.5, 2.0, 5.0)}. Source domains remain unchanged; target domains are shifted. We report normalized target-domain scores (mean $\pm$ std over three seeds). The best score in each setting is shown in \textbf{bold}.}
\label{tab:dynamics_shift}
\resizebox{0.7\textwidth}{!}{%
\begin{tabular}{c|c|cccccc|c}
\toprule
Env & Level & BOSA & IQL & DARA & SRPO & OTDF & MOBODY & CrossDICE \\
\midrule
\multirow{4}{*}{\makecell{HalfCheetah\\Gravity}}
 & 0.1 & 9.31$\pm$1.94   & 9.62$\pm$4.27   & 12.90$\pm$1.01  & \bs{32.94$\pm$1.65} & 11.88$\pm$3.51 & 14.18$\pm$1.06 & \sbest{16.94$\pm$3.86} \\
 & 0.5 & 43.96$\pm$5.68  & 44.23$\pm$2.93  & \sbest{46.11$\pm$1.93} & 41.99$\pm$1.63 & 40.70$\pm$7.70 & \bs{47.18$\pm$1.23} & 41.41$\pm$0.76 \\
 & 2.0 & 27.86$\pm$0.94  & 31.34$\pm$1.68  & 31.85$\pm$1.31  & 32.24$\pm$1.97 & 26.14$\pm$2.71 & \bs{41.60$\pm$7.35} & 27.52$\pm$1.91 \\
 & 5.0 & 17.95$\pm$11.97 & 44.00$\pm$23.13 & 27.67$\pm$17.01 & $-2.33\pm$0.69 & 23.95$\pm$18.28 & \bs{83.05$\pm$1.21} & \sbest{74.82$\pm$0.29} \\
\midrule
\multirow{4}{*}{\makecell{HalfCheetah\\Friction}}
 & 0.1 & 12.53$\pm$3.61 & 26.39$\pm$11.35 & 23.69$\pm$16.46 & 17.36$\pm$0.73 & 10.06$\pm$1.76 & \sbest{57.53$\pm$2.49} & \bs{60.29$\pm$0.29} \\
 & 0.5 & 68.93$\pm$0.35 & \sbest{69.80$\pm$0.64} & 64.89$\pm$3.04 & \bs{109.18$\pm$2.15} & 67.72$\pm$0.48 & 69.54$\pm$0.48 & 56.08$\pm$1.18 \\
 & 2.0 & 46.53$\pm$0.37 & 46.04$\pm$2.04  & 46.25$\pm$2.36 & \bs{75.19$\pm$1.54} & 45.33$\pm$0.30 & \sbest{50.02$\pm$3.26} & 44.37$\pm$1.69 \\
 & 5.0 & 44.07$\pm$9.07 & 44.96$\pm$6.78  & 40.06$\pm$7.87 & 5.10$\pm$1.96  & 40.51$\pm$10.89 & \sbest{59.20$\pm$4.91} & \bs{61.68$\pm$2.78} \\
\midrule
\multirow{4}{*}{\makecell{Ant\\Gravity}}
 & 0.1 & 25.58$\pm$2.21 & 12.53$\pm$1.11 & 11.03$\pm$1.24 & 13.78$\pm$1.81 & 19.45$\pm$5.12 & \sbest{37.09$\pm$2.12} & \bs{38.21$\pm$1.65} \\
 & 0.5 & 19.03$\pm$4.41 & 10.09$\pm$2.00 & 9.04$\pm$1.35  & 7.02$\pm$2.73  & \sbest{45.10$\pm$12.40} & 37.44$\pm$2.79 & \bs{69.69$\pm$2.31} \\
 & 2.0 & 41.77$\pm$1.52 & 37.17$\pm$0.96 & 36.64$\pm$0.82 & 4.17$\pm$2.03  & 37.34$\pm$0.64 & \sbest{45.83$\pm$1.71} & \bs{73.25$\pm$0.16} \\
 & 5.0 & 31.94$\pm$0.69 & 31.59$\pm$0.35 & 31.01$\pm$0.39 & 8.45$\pm$1.24  & 34.89$\pm$0.21 & \sbest{65.45$\pm$3.23} & \bs{72.46$\pm$0.02} \\
\midrule
\multirow{4}{*}{\makecell{Ant\\Friction}}
 & 0.1 & \bs{58.95$\pm$0.71} & 55.56$\pm$0.46 & 55.12$\pm$0.24 & 2.55$\pm$3.45  & 51.99$\pm$0.48 & \sbest{58.79$\pm$0.11} & 58.33$\pm$0.04 \\
 & 0.5 & 59.72$\pm$3.57 & 59.28$\pm$0.80 & 58.92$\pm$0.80 & 6.57$\pm$1.76  & 57.62$\pm$0.91 & \sbest{62.41$\pm$4.10} & \bs{64.53$\pm$3.16} \\
 & 2.0 & 20.18$\pm$3.79 & 19.84$\pm$3.20 & 17.54$\pm$2.47 & 10.81$\pm$2.09 & 32.21$\pm$3.47 & \sbest{47.41$\pm$4.40} & \bs{66.94$\pm$0.82} \\
 & 5.0 & 9.07$\pm$0.88  & 7.75$\pm$0.25  & 7.80$\pm$0.12  & 11.72$\pm$1.86 & 14.05$\pm$7.94 & \sbest{31.17$\pm$5.57} & \bs{48.93$\pm$4.93} \\
\midrule
\multirow{4}{*}{\makecell{Walker2d\\Gravity}}
 & 0.1 & 18.75$\pm$12.02 & 16.04$\pm$7.60  & 20.12$\pm$5.74  & 13.67$\pm$3.19 & 62.61$\pm$6.74 & \sbest{65.85$\pm$5.08} & \bs{67.73$\pm$3.22} \\
 & 0.5 & 40.09$\pm$20.37 & 42.05$\pm$10.52 & 29.72$\pm$16.02 & \bs{56.28$\pm$2.34} & 36.60$\pm$2.30 & 43.57$\pm$2.32 & 35.94$\pm$0.79 \\
 & 2.0 & 8.91$\pm$2.28   & 25.69$\pm$10.70 & 32.20$\pm$1.05  & 8.52$\pm$0.82  & \sbest{37.55$\pm$2.19} & \bs{44.32$\pm$4.58} & 32.54$\pm$3.11 \\
 & 5.0 & 5.25$\pm$0.50   & 5.42$\pm$0.29   & \sbest{5.44$\pm$0.08} & 5.12$\pm$0.46 & 4.89$\pm$0.06 & \bs{46.05$\pm$20.73} & 5.24$\pm$0.29 \\
\midrule
\multirow{4}{*}{\makecell{Walker2d\\Friction}}
 & 0.1 & 7.88$\pm$1.88   & 5.72$\pm$0.23  & 5.65$\pm$0.06  & 9.02$\pm$0.81  & \sbest{30.84$\pm$8.48} & 28.23$\pm$9.13 & \bs{65.61$\pm$1.82} \\
 & 0.5 & 63.94$\pm$20.40 & 66.26$\pm$3.03 & 68.81$\pm$1.12 & $-0.23\pm$0.45 & 72.24$\pm$9.60 & \sbest{76.96$\pm$1.99} & 69.52$\pm$3.88 \\
 & 2.0 & 39.06$\pm$17.36 & 65.40$\pm$7.13 & 72.91$\pm$0.37 & 15.51$\pm$2.73 & 61.72$\pm$15.66 & \sbest{73.74$\pm$0.49} & \bs{75.43$\pm$0.49} \\
 & 5.0 & 10.07$\pm$4.91  & 5.39$\pm$0.03  & 5.36$\pm$0.28  & 4.94$\pm$0.66  & 15.60$\pm$10.18 & \sbest{27.38$\pm$3.87} & \bs{41.95$\pm$7.91} \\
\midrule
\multirow{4}{*}{\makecell{Hopper\\Gravity}}
 & 0.1 & 27.82$\pm$13.41 & 13.10$\pm$0.98 & 23.40$\pm$11.62 & 17.62$\pm$1.66 & 32.70$\pm$2.02 & \sbest{36.25$\pm$1.50} & \bs{37.89$\pm$0.68} \\
 & 0.5 & 28.54$\pm$12.77 & 16.24$\pm$7.89 & 12.86$\pm$0.18  & \sbest{67.06$\pm$3.60} & 32.40$\pm$8.00 & 33.57$\pm$6.71 & \bs{79.20$\pm$2.22} \\
 & 2.0 & 11.84$\pm$2.37  & 16.10$\pm$1.64 & 14.65$\pm$2.47  & 12.09$\pm$0.71 & 20.35$\pm$1.74 & \sbest{23.79$\pm$2.09} & \bs{24.77$\pm$0.45} \\
 & 5.0 & 7.36$\pm$0.13   & 8.12$\pm$0.16  & 7.90$\pm$1.27   & 7.48$\pm$0.51  & \bs{8.57$\pm$0.06} & 8.06$\pm$0.03 & \sbest{8.35$\pm$0.45} \\
\midrule
\multirow{4}{*}{\makecell{Hopper\\Friction}}
 & 0.1 & 25.55$\pm$2.69 & 24.16$\pm$4.50 & 26.13$\pm$4.24 & 18.21$\pm$0.85 & 24.29$\pm$1.05 & \sbest{51.19$\pm$2.56} & \bs{64.80$\pm$3.02} \\
 & 0.5 & 25.22$\pm$4.48 & 23.56$\pm$1.68 & 26.94$\pm$2.86 & 18.41$\pm$1.31 & 30.49$\pm$5.87 & \bs{41.34$\pm$0.49} & 36.27$\pm$6.99 \\
 & 2.0 & 10.32$\pm$0.06 & 10.15$\pm$0.06 & 10.15$\pm$0.03 & 9.71$\pm$0.37  & 10.57$\pm$0.27 & \sbest{11.00$\pm$0.14} & \bs{11.15$\pm$0.01} \\
 & 5.0 & 7.90$\pm$0.06  & 7.93$\pm$0.01  & 7.86$\pm$0.05  & 7.76$\pm$0.26 & 8.02$\pm$0.04 & 8.07$\pm$0.04 & \sbest{8.16$\pm$0.05} \\
\midrule
Total & & 875.88 & 901.52 & 890.62 & 647.91 & 1048.38 & \sbest{1427.26} & \bs{1540.00} \\
\bottomrule
\end{tabular}%
}
\end{table*}
\paragraph{Experimental setting.}
To answer the question (\textbf{Q2}), we evaluate CrossDICE under systematically varied gravity and friction shifts following the ODRL benchmark \citep{lyu2024odrl}. The source environment remains unchanged, while the corresponding physical parameter in the target environment is scaled by a factor from $\{0.1,0.5,2.0,5.0\}$. Values below one represent weaker gravity or friction relative to the source domain, whereas values above one represent stronger dynamics parameters. We still consider 4 locomotion tasks under both gravity and friction shifts, yielding 32 evaluation settings. Medium-quality offline datasets are used in both the source and target domains. We compare CrossDICE against BOSA, IQL, DARA, SRPO, OTDF, and
MOBODY. Results for all baselines except OTDF are taken from
\citet{guo2026mobody}. For OTDF, we conduct separate experiments and
tune its hyperparameters following the recommendations in the original paper \citep{lyu2025otdf}. Table~\ref{tab:dynamics_shift} reports the normalized target-domain scores as the mean and standard deviation over three random seeds.

\paragraph{Performance Comparison.}
As summarized in Table~\ref{tab:dynamics_shift}, CrossDICE achieves
the strongest aggregate performance across the 32 gravity- and
friction-shift settings. Its total normalized score is 1540.00,
exceeding the strongest baseline, MOBODY, with 1427.26, by 7.9\% and
outperforming OTDF, with 1048.38, by 46.9\%. CrossDICE achieves the
highest score in 18 settings and ranks within the top two in 22
settings. The improvements are particularly consistent on Ant, where CrossDICE
achieves the best performance at all four gravity-shift levels and at
three of the four friction-shift levels. It also obtains the highest
score in three of the four Hopper gravity settings and three of the
four Walker2d friction settings. These results demonstrate that
CrossDICE can effectively leverage source-domain data across both
weaker and stronger target dynamics.


\subsection{Ablation Study}
\label{sec:ablation}
\begin{figure}[ht]
    \centering
    \includegraphics[width=0.49\linewidth]{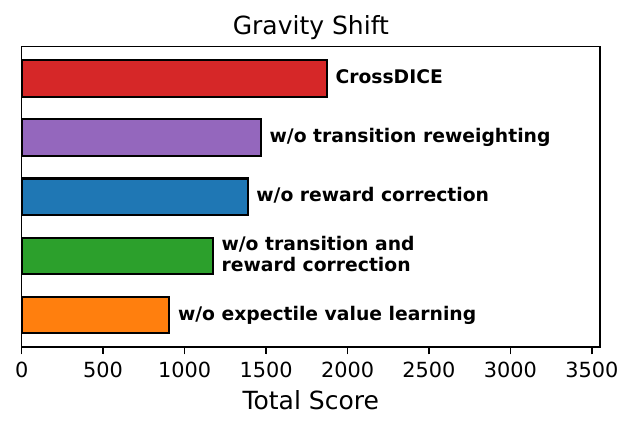}
    \hfill
    \includegraphics[width=0.49\linewidth]{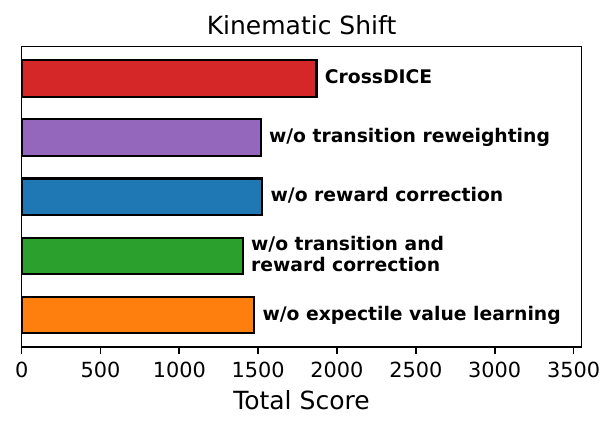}
    \caption{\textbf{Ablation study of components in CrossDICE.}}
    \label{fig:ablation}
\end{figure}
To answer \textbf{Q3}, we remove transition reweighting, reward
correction, both corrections, or expectile value learning. As shown in Figure~\ref{fig:ablation}, full CrossDICE achieves the highest score under both dynamics shifts. Removing either correction reduces
performance, while removing both causes a larger degradation,
demonstrating their complementary roles. Expectile value learning is
particularly important under gravity shifts and also improves
performance under kinematic shifts.

\section{Conclusion}
We introduced CrossDICE, which derives reward correction and
source-transition weighting jointly from a target-domain DICE
objective. Its mixture dual enables source-data reuse while preserving target-domain Bellman backups, and its practical implementation combines weighted critic learning, expectile value estimation, and target-behavior regularization. Experiments demonstrate strong
performance across diverse dynamics shifts. A limitation is its
reliance on estimated density ratios, which may be inaccurate when the domains have limited overlap.

\section*{Acknowledgments}
This research/project is supported by the National Research Foundation, Singapore under 
its AI Singapore Programme (AISG Award No: AISG3-PhD-2026-01-067T).


\bibliography{aaai2027}

\newpage
\appendix
\onecolumn
\input{appendix}

\end{document}

%% file: appendix.tex
\section{Related Work}

\paragraph{Cross-domain offline RL.}
Cross-domain offline RL improves policy learning in a data-limited target domain by leveraging offline data collected from a source domain with different transition dynamics \citep{liu2022dara,lyu2024odrl}. Existing methods primarily address dynamics mismatch through reward modification or selective source-data reuse. Reward-based methods estimate the source-target dynamics gap and incorporate it into the learning signal. DARC derives a transition-density-ratio reward correction for online off-dynamics transfer \citep{eysenbach2021darc}, while DARA adapts this mechanism to the fully offline setting \citep{liu2022dara}. Related approaches construct penalties from representation mismatch or combine dynamics-aware reward correction with imitation learning \citep{lyu2024par,guo2024darail}. However, these reward corrections are generally incorporated into a separately selected offline RL objective.

Another line of work determines which source transitions should contribute to target-domain learning. VGDF evaluates source data through value-target proximity \citep{xu2023vgdf}, IGDF learns contrastive representations for data filtering \citep{wen2024igdf}, and BOSA imposes support constraints to reduce the influence of incompatible source data \citep{liu2024bosa}. OTDF aligns the source and target datasets through optimal transport and selects source transitions according to the resulting coupling \citep{lyu2025otdf}. Data-generation approaches such as xTED and DmC edit or generate source transitions to make them more consistent with the target domain \citep{niu2024xted,lephamvan2025dmc}. Model-based methods provide another approach to overcoming limited target-domain coverage. MOBODY learns target dynamics jointly from the source and target datasets through a shared latent representation with domain-specific action encoders, and generates synthetic target-domain transitions through model rollouts \citep{guo2026mobody}. 

CrossDICE differs from these approaches in both its formulation and learning mechanism. It does not explicitly select, edit, or generate transitions, nor does it require learning a target-domain dynamics model. Instead, CrossDICE derives a visitation-level reward correction and transition-density-ratio-weighted Bellman backups jointly from a single target-domain offline RL objective, allowing all source transitions to contribute through continuous weights.

\paragraph{DICE Methods.}
Distribution Correction Estimation (DICE) was first introduced for estimating stationary distribution ratios from off-policy data \citep{nachum2019dualdice}. The key idea is to formulate learning objectives directly over valid visitation distributions and use Bellman flow constraints, Lagrangian duality, and density-ratio estimation to obtain tractable objectives that can be optimized using fixed datasets \citep{nachum2020duality}. This framework has since been applied successfully across a broad range of reinforcement learning problems, including offline RL \citep{lee2021optidice,mao2024odice}, constrained RL \citep{lee2022coptidice}, off-policy evaluation \cite{Zhang2020GenDICE, yang2020off}, reward learning \cite{li2023mind}, unsupervised RL \citep{lee2025semdice}, and imitation learning \citep{kim2022demodice,kim2022lobsdice,ma2022smodice,sikchi2024dualrl, pham2025iostom, pham2026redice}. However, existing DICE formulations typically assume that all samples are generated under a common transition function. CrossDICE extends the DICE framework to cross-domain offline RL, where the source and target datasets follow different transition dynamics.

\section{Missing Proofs and Derivations} 
\subsection{Complete derivation of transforming objective function \eqref{eq:dice-primal} to \eqref{eq:dice-dual}}\label{derivation-v-dice}

We recall that the primal DICE formulation is as follows:
\begin{align}
\max_{d\geq 0}\quad
&
\E_{(s,a)\sim d}[r(s,a)]
-
\alpha D_f\left(d\,\|\,d^{\mathcal D}\right)
\label{eq:dice-primal-derivation}
\\
\text{s.t.}\quad
&
\sum_a d(s,a)
=
(1-\gamma)d_0(s)
+
\gamma(\mathcal P_{\star}d)(s),
\quad \forall s,
\notag
\end{align}
where
$(\mathcal P_{\star}d)(s)
=
\sum_{\bar{s},\bar{a}}
d(\bar{s},\bar{a})
\mathcal P(s|\bar{s},\bar{a}),
$
and
$D_f\left(d\,\|\,d^{\mathcal D}\right)=\E_{(s,a)\sim d^{\mathcal D}}\left[f\left(\frac{d(s,a)}{d^{\mathcal D}(s,a)}\right)\right].$

We apply Lagrangian duality to convert the primal formulation into an
unconstrained problem with dual variables $V$:
\begin{align}
&\min_V\max_{d\geq 0}\;
\E_{(s,a)\sim d}[r(s,a)]
-
\alpha D_f\left(d\,\|\,d^{\mathcal D}\right)
+\sum_s V(s)
\left(
(1-\gamma)d_0(s)
+
\gamma(\mathcal P_{\star}d)(s)
-
\sum_a d(s,a)
\right)
\notag\\
={}&
\min_V\max_{d\geq 0}\;
(1-\gamma)\sum_s d_0(s)V(s)
+ \E_{(s,a)\sim d}[r(s,a)]+
\gamma\E_{(s,a)\sim d}[\sum_{s'}\mathcal P(s'|s,a)V(s')]
- \E_{(s,a)\sim d}[V(s)]
\notag\\
&\qquad-
\alpha
\E_{(s,a)\sim d^{\mathcal D}}
\left[
f\left(
\frac{d(s,a)}{d^{\mathcal D}(s,a)}
\right)
\right].
\label{eq:dice-lagrangian-expanded}
\end{align}

Let
$w(s,a)=\frac{d(s,a)}{d^{\mathcal D}(s,a)}$ denote the distribution correction, or density ratio. Since
$d(s,a)=d^{\mathcal D}(s,a)w(s,a)$, the Lagrangian can be rewritten as
\begin{align}
\min_V\max_{w\geq 0}\quad
&
(1-\gamma)\E_{s\sim d_0}[V(s)]
\notag +
\E_{(s,a)\sim d^{\mathcal D}}
\Bigg[
w(s,a)
\left(
r(s,a)
+
\gamma
\sum_{s'}\mathcal P(s'|s,a)V(s')
-
V(s)
\right)
\Bigg]
\notag\\
&-
\alpha
\E_{(s,a)\sim d^{\mathcal D}}
\left[
f\big(w(s,a)\big)
\right].
\label{eq:last-dual-step}
\end{align}

We first focus on solving the inner maximization in
\eqref{eq:last-dual-step}. Let
\begin{equation}
\delta_V(s,a)
=
r(s,a)
+
\gamma
\sum_{s'}
\mathcal P(s'|s,a)V(s')
-
V(s).
\label{eq:bellman-residual-derivation}
\end{equation}
The inner optimization can then be written as
\begin{equation}
\max_{w\geq 0}\;
\E_{(s,a)\sim d^{\mathcal D}}
\left[
w(s,a)\delta_V(s,a)
-
\alpha f\big(w(s,a)\big)
\right].
\label{eq:dice-inner-max}
\end{equation}

We handle the constraint $w\geq 0$ using nonnegative Lagrange
multipliers $\lambda(s,a)$:
\begin{align}
\min_{\lambda\geq 0}\max_w\;
\E_{(s,a)\sim d^{\mathcal D}}
\Big[
&w(s,a)\delta_V(s,a)
-
\alpha f\big(w(s,a)\big)
\notag\\
&+
\lambda(s,a)w(s,a)
\Big].
\label{eq:dice-inner-lagrangian}
\end{align}
Under strong duality, the solution satisfies the following KKT
conditions:
\begin{align}
&w^*(s,a)\geq 0,
&&\forall s,a,
&&\text{(primal feasibility)}
\\
&\lambda^*(s,a)\geq 0,
&&\forall s,a,
&&\text{(dual feasibility)}
\\
&\delta_V(s,a)
-
\alpha f'\big(w^*(s,a)\big)
+
\lambda^*(s,a)
=0,
&&\forall s,a,
&&\text{(stationarity)}
\\
&\lambda^*(s,a)w^*(s,a)=0,
&&\forall s,a,
&&\text{(complementary slackness).}
\end{align}

When $f$ is differentiable and strictly convex, these conditions give
the following closed-form distribution correction:
\begin{equation}
w^*(s,a)
=
\max
\left\{
0,\,
(f')^{-1}
\left(
\frac{\delta_V(s,a)}{\alpha}
\right)
\right\},
\label{eq:dice-ratio-solution}
\end{equation}
whenever the inverse is well defined.

This allows us to eliminate $w$ from
\eqref{eq:last-dual-step}. Define the nonnegative convex conjugate
\begin{equation}
\fstar(x)
=
\sup_{u\geq 0}
\left\{
ux-f(u)
\right\}.
\label{eq:nonnegative-conjugate-derivation}
\end{equation}
Equivalently, when the optimizer is unique,
\begin{equation}
\fstar(x)
=
u^*(x)x-f\big(u^*(x)\big),
\qquad
u^*(x)
=
\max\left\{0,(f')^{-1}(x)\right\}.
\end{equation}
Therefore,
\begin{align}
\max_{w(s,a)\geq 0}
\left\{
w(s,a)\delta_V(s,a)
-
\alpha f\big(w(s,a)\big)
\right\}
=
\alpha
\fstar
\left(
\frac{\delta_V(s,a)}{\alpha}
\right).
\end{align}
Substituting this result into \eqref{eq:last-dual-step} gives an
optimization problem depending only on $V$:
\begin{align}
\min_V\quad
&
(1-\gamma)\E_{s\sim d_0}[V(s)]
\notag +
\alpha
\E_{(s,a)\sim d^{\mathcal D}}
\left[
\fstar
\left(
\frac{\delta_V(s,a)}{\alpha}
\right)
\right].
\label{eq:v-dice-original}
\end{align}

Finally, recall the state-action Bellman operator
\begin{equation}
\TV{V}(s,a)
=
r(s,a)
+
\gamma
\E_{s'\sim\mathcal P(\cdot|s,a)}
[V(s')].
\end{equation}
The Bellman residual in
\eqref{eq:bellman-residual-derivation} can therefore be written as
\begin{equation}
\delta_V(s,a)
=
\TV{V}(s,a)-V(s).
\end{equation}
Hence, the value-only DICE dual becomes
\begin{align}
\min_V\quad
&
(1-\gamma)\E_{s\sim d_0}[V(s)]
+\alpha
\E_{(s,a)\sim d^{\mathcal D}}
\left[
\fstar
\left(
\frac{\TV{V}(s,a)-V(s)}
     {\alpha}
\right)
\right],\label{eq:append-dual}
\end{align}
which recovers \eqref{eq:dice-dual}. Moreover, once an optimal dual solution $V^{*}$ is obtained, the optimal distribution correction is recovered pointwise by applying \eqref{eq:dice-ratio-solution} for $V^{*}$:

$$\frac{d^{*}(s,a)}{d^{\mathcal D}(s,a)}
= \max\left\{0,(f')^{-1}\left(\frac{\TV{V^{*}}(s,a)-V^{*}(s)}{\alpha}\right)\right\}$$

\subsection{Proof of Theorem \ref{thm:dual}} \label{app:proof_theory1}
\begin{proof}
Recall that the equal source-target mixture is defined as
\begin{equation}
\Mix(s,a)
=
\frac{\dsrc(s,a)+\dtar(s,a)}{2}.
\end{equation}
For any feasible visitation distribution $d$ satisfying
$D_{\mathrm{KL}}(d\|\dtar)<\infty$, we have
$d\ll\dtar$. Moreover, since
$\Mix(s,a)\geq\frac{1}{2}\dtar(s,a)$, it follows that
$d\ll\Mix$. Therefore, the KL divergence admits the following
change-of-reference decomposition:
\begin{align}
D_{\mathrm{KL}}(d\|\dtar)
&=
\E_{(s,a)\sim d}
\left[
\log
\frac{d(s,a)}{\dtar(s,a)}
\right]
\notag\\
&=
\E_{(s,a)\sim d}
\left[
\log
\frac{d(s,a)}{\Mix(s,a)}
\right]
+
\E_{(s,a)\sim d}
\left[
\log
\frac{\Mix(s,a)}{\dtar(s,a)}
\right]
\notag\\
&=
D_{\mathrm{KL}}(d\|\Mix)
+
\E_{(s,a)\sim d}
\left[
\log
\frac{\Mix(s,a)}{\dtar(s,a)}
\right].
\label{eq:kl-change-reference-proof}
\end{align}
Substituting \eqref{eq:kl-change-reference-proof} into the objective
of \eqref{eq:target-primal} gives
\begin{align}
&\E_{(s,a)\sim d}[r(s,a)]
-
\alpha D_{\mathrm{KL}}(d\|\dtar)
\notag\\
={}&
\E_{(s,a)\sim d}
\left[
r(s,a)
-
\alpha
\log
\frac{\Mix(s,a)}{\dtar(s,a)}
\right]
-
\alpha D_{\mathrm{KL}}(d\|\Mix)
\notag\\
={}&
\E_{(s,a)\sim d}[\rhat(s,a)]
-
\alpha D_{\mathrm{KL}}(d\|\Mix),
\label{eq:equivalent-mixture-primal-proof}
\end{align}
where
\begin{equation}
\rhat(s,a)
=
r(s,a)
-
\alpha
\log
\frac{\Mix(s,a)}{\dtar(s,a)}.
\end{equation}
Hence, \eqref{eq:target-primal} is equivalent to
\begin{align}
\max_{d\geq0}\quad
&
\E_{(s,a)\sim d}[\rhat(s,a)]
-
\alpha D_{\mathrm{KL}}(d\|\Mix)
\label{eq:mixture-primal-proof}
\\
\text{s.t.}\quad
&
\sum_a d(s,a)
=
(1-\gamma)d_0(s)
+
\gamma(\Ptar_{\star}d)(s),
\quad\forall s.
\notag
\end{align}
We can now directly apply the result derived in
Section~\ref{derivation-v-dice}, with
\[
d^{\mathcal D}\leftarrow\Mix,
\qquad
\mathcal P\leftarrow\Ptar,
\qquad
r\leftarrow\rhat.
\]
This gives the dual objective
\begin{equation}
\min_V\;
(1-\gamma)\E_{s\sim d_0}[V(s)]
+\alpha
\E_{(s,a)\sim\Mix}
\left[
\fstar_{\mathrm{KL}}
\left(
\frac{\TVtar{V}(s,a)-V(s)}{\alpha}
\right)
\right].
\label{eq:mixture-dual-general-proof}
\end{equation}

For the KL generator, we use the variant from \cite{schulman2020klapprox} with $f_{\mathrm{KL}}(u)=u\log u-u+1$
we have
\[
\fstar_{\mathrm{KL}}(x)=e^x-1,
\qquad
(f_{\mathrm{KL}}')^{-1}(x)=e^x.
\]
Hence, \eqref{eq:mixture-dual-general-proof} becomes
$$
\min_V\;
(1-\gamma)\E_{s\sim d_0}[V(s)]
+ \alpha
\E_{(s,a)\sim\Mix}
\left[
\exp
\left(
\frac{\TVtar{V}(s,a)-V(s)}{\alpha}
\right)
-1
\right],
$$
which is exactly \eqref{eq:mix-dual}.

Finally, applying the optimal distribution-correction result from
Section~\ref{derivation-v-dice} yields
$$
\frac{d^*(s,a)}{\Mix(s,a)}
=
\exp
\left(
\frac{\TVtar{V^*}(s,a)-V^*(s)}{\alpha}
\right),
$$
which proves \eqref{eq:ratio-opt}.
\end{proof}

\subsection{Proof of Proposition~\ref{prop:q-consistency}}
\label{app:proof-q-consistency}

\begin{proof}
Fix a value function $V$ and a state-action pair $(s,a)$. Define the
sample Bellman target
\begin{equation}
Y_V(s,a,s')
=
\TVemp{V}(s,a,s')
=
\rhat(s,a)+\gamma V(s').
\label{eq:sample-bellman-target-proof}
\end{equation}
We show that the target-domain regression term and the
importance-weighted source-domain regression term have the same
conditional minimizer.

\paragraph{Target-domain term.}
For a target-domain transition,
$s'\sim\Ptar(\cdot|s,a)$. Let $q$ denote the value assigned to
$Q(s,a)$. The corresponding conditional squared loss is
\begin{equation}
\mathcal L_{\mathrm{tar}}(q|s,a)
=
\E_{s'\sim\Ptar(\cdot|s,a)}
\left[
\left(
Y_V(s,a,s')-q
\right)^2
\right].
\label{eq:target-conditional-loss}
\end{equation}
The minimizer of a squared loss is the conditional mean of its
regression target. Therefore,
\begin{align}
q_{\mathrm{tar}}^*
&=
\E_{s'\sim\Ptar(\cdot|s,a)}
\left[
Y_V(s,a,s')
\right]
\notag\\
&=
\rhat(s,a)
+
\gamma
\E_{s'\sim\Ptar(\cdot|s,a)}
\left[
V(s')
\right]
\notag\\
&=
\TVtar{V}(s,a).
\label{eq:target-loss-minimizer}
\end{align}

\paragraph{Weighted source-domain term.}
For a source-domain transition, the successor instead follows
$s'\sim\Psrc(\cdot|s,a)$. The conditional weighted regression loss is
\begin{equation}
\mathcal L_{\mathrm{src}}(q|s,a)
=
\E_{s'\sim\Psrc(\cdot|s,a)}
\left[
w(s,a,s')
\left(
Y_V(s,a,s')-q
\right)^2
\right],
\label{eq:source-conditional-loss}
\end{equation}
where
\begin{equation}
w(s,a,s')
=
\frac{\Ptar(s'|s,a)}
     {\Psrc(s'|s,a)}.
\label{eq:exact-transition-ratio-proof}
\end{equation}
This ratio is well defined under the assumption that
$\Ptar(\cdot|s,a)$ is absolutely continuous with respect to
$\Psrc(\cdot|s,a)$.

Differentiating \eqref{eq:source-conditional-loss} with respect to
$q$ gives
\begin{equation}
\frac{\partial
\mathcal L_{\mathrm{src}}(q|s,a)}
{\partial q}
=
-2
\E_{s'\sim\Psrc(\cdot|s,a)}
\left[
w(s,a,s')
\left(
Y_V(s,a,s')-q
\right)
\right].
\label{eq:source-loss-derivative}
\end{equation}
Setting the derivative to zero yields
\begin{equation}
q_{\mathrm{src}}^*
=
\frac{
\E_{s'\sim\Psrc(\cdot|s,a)}
\left[
w(s,a,s')Y_V(s,a,s')
\right]
}{
\E_{s'\sim\Psrc(\cdot|s,a)}
\left[
w(s,a,s')
\right]
}.
\label{eq:weighted-mse-minimizer}
\end{equation}

The denominator satisfies
\begin{align}
\E_{s'\sim\Psrc(\cdot|s,a)}
\left[
w(s,a,s')
\right]
&=
\int
\Psrc(s'|s,a)
\frac{\Ptar(s'|s,a)}
     {\Psrc(s'|s,a)}
\,ds'
\notag\\
&=
\int
\Ptar(s'|s,a)\,ds'
=
1.
\label{eq:weight-normalization-proof}
\end{align}
Similarly,
\begin{align}
&\E_{s'\sim\Psrc(\cdot|s,a)}
\left[
w(s,a,s')V(s')
\right]
\notag\\
&=
\int
\Psrc(s'|s,a)
\frac{\Ptar(s'|s,a)}
     {\Psrc(s'|s,a)}
V(s')\,ds'
\notag\\
&=
\E_{s'\sim\Ptar(\cdot|s,a)}
\left[
V(s')
\right].
\label{eq:weighted-value-expectation-proof}
\end{align}
Because $\rhat(s,a)$ does not depend on the successor state, we have
\begin{align}
&\E_{s'\sim\Psrc(\cdot|s,a)}
\left[
w(s,a,s')Y_V(s,a,s')
\right]
\notag\\
&=
\rhat(s,a)
\E_{s'\sim\Psrc(\cdot|s,a)}
\left[
w(s,a,s')
\right]
\notag\\
&\quad+
\gamma
\E_{s'\sim\Psrc(\cdot|s,a)}
\left[
w(s,a,s')V(s')
\right]
\notag\\
&=
\rhat(s,a)
+
\gamma
\E_{s'\sim\Ptar(\cdot|s,a)}
\left[
V(s')
\right].
\label{eq:weighted-target-proof}
\end{align}
Substituting \eqref{eq:weight-normalization-proof} and
\eqref{eq:weighted-target-proof} into
\eqref{eq:weighted-mse-minimizer} gives
\begin{align}
q_{\mathrm{src}}^*
&=
\rhat(s,a)
+
\gamma
\E_{s'\sim\Ptar(\cdot|s,a)}
\left[
V(s')
\right]
\notag\\
&=
\TVtar{V}(s,a).
\label{eq:source-loss-minimizer}
\end{align}

Thus, the target-domain term and the importance-weighted source-domain
term have the same conditional minimizer:
\[
q_{\mathrm{tar}}^*
=
q_{\mathrm{src}}^*
=
\TVtar{V}(s,a).
\]
Consequently, over an unrestricted function class, the population
critic objective in \eqref{eq:qloss} is minimized by
\[
Q_V(s,a)=\TVtar{V}(s,a)
\]
on the state-action support of the source-target mixture.
\end{proof}

\subsection{Proof of Proposition~\ref{prop:softv}}
\label{app:proof-softv}

\begin{proof}
Fix a critic $Q$ and let $\alpha>0$. Recall that
$d_{\mathrm{mix}}^{S}(s)$ denotes the state marginal of the mixture
visitation distribution:
\begin{equation}
d_{\mathrm{mix}}^{S}(s)
=
\sum_a \Mix(s,a).
\end{equation}
For every state satisfying $d_{\mathrm{mix}}^{S}(s)>0$, the
corresponding conditional action distribution is
\begin{equation}
\mu_{\mathrm{mix}}(a|s)
=
\frac{\Mix(s,a)}
     {d_{\mathrm{mix}}^{S}(s)}.
\end{equation}
Therefore, the mixture visitation distribution factorizes as
\begin{equation}
\Mix(s,a)
=
d_{\mathrm{mix}}^{S}(s)
\mu_{\mathrm{mix}}(a|s).
\label{eq:mix-factorization-proof}
\end{equation}

The practical value objective in \eqref{eq:vloss} is
\begin{align}
\mathcal{L}(V)
={}&
(1-\gamma)
\E_{s\sim d_{\mathrm{mix}}^{S}}[V(s)]
\notag+
\alpha
\E_{(s,a)\sim\Mix}
\left[
\exp
\left(
\frac{Q(s,a)-V(s)}{\alpha}
\right)
-1
\right].
\end{align}

Expanding both expectations and applying
\eqref{eq:mix-factorization-proof} gives
\begin{align}
\mathcal{L}(V)
={}&
(1-\gamma)
\sum_s d_{\mathrm{mix}}^{S}(s)V(s)
+\alpha
\sum_s d_{\mathrm{mix}}^{S}(s)
\sum_a
\mu_{\mathrm{mix}}(a|s)
\left[
\exp
\left(
\frac{Q(s,a)-V(s)}{\alpha}
\right)
-1
\right]
\notag\\
={}&
\sum_s d_{\mathrm{mix}}^{S}(s)
\Bigg[
(1-\gamma)V(s)
+\alpha
\E_{a\sim\mu_{\mathrm{mix}}(\cdot|s)}
\left[
\exp
\left(
\frac{Q(s,a)-V(s)}{\alpha}
\right)
-1
\right]
\Bigg].
\label{eq:vloss-statewise-proof}
\end{align}
Because $Q$ is fixed and $V(s)$ appears only in the term associated
with state $s$, the optimization is separable across states. States
satisfying $d_{\mathrm{mix}}^{S}(s)=0$ do not contribute to the
objective. For a fixed state satisfying
$d_{\mathrm{mix}}^{S}(s)>0$, let $v=V(s)$ and define
\begin{equation}
\ell_s(v)
=
(1-\gamma)v
+
\alpha
\E_{a\sim\mu_{\mathrm{mix}}(\cdot|s)}
\left[
\exp
\left(
\frac{Q(s,a)-v}{\alpha}
\right)
-1
\right].
\label{eq:statewise-vloss-proof}
\end{equation}

Differentiating with respect to $v$ gives
\begin{align}
\ell_s'(v)
&=
(1-\gamma)
+
\alpha
\E_{a\sim\mu_{\mathrm{mix}}(\cdot|s)}
\left[
\exp
\left(
\frac{Q(s,a)-v}{\alpha}
\right)
\left(-\frac{1}{\alpha}\right)
\right]
\notag\\
&=
(1-\gamma)
-
\E_{a\sim\mu_{\mathrm{mix}}(\cdot|s)}
\left[
\exp
\left(
\frac{Q(s,a)-v}{\alpha}
\right)
\right].
\label{eq:softv-first-derivative-proof}
\end{align}
The second derivative is
\begin{equation}
\ell_s''(v)
=
\frac{1}{\alpha}
\E_{a\sim\mu_{\mathrm{mix}}(\cdot|s)}
\left[
\exp
\left(
\frac{Q(s,a)-v}{\alpha}
\right)
\right]
>0.
\label{eq:softv-second-derivative-proof}
\end{equation}
Thus, $\ell_s$ is strictly convex. Moreover,
$\ell_s'(v)\rightarrow-\infty$ as $v\rightarrow-\infty$, while
$\ell_s'(v)\rightarrow1-\gamma>0$ as $v\rightarrow+\infty$.
Consequently, $\ell_s$ has a unique stationary point, which is also
its unique global minimizer.

Setting
$\ell_s'(V_{\alpha}^{*}(s))=0$ yields
\begin{equation}
\E_{a\sim\mu_{\mathrm{mix}}(\cdot|s)}
\left[
\exp
\left(
\frac{Q(s,a)-V_{\alpha}^{*}(s)}{\alpha}
\right)
\right]
=
1-\gamma.
\label{eq:softv-stationarity-proof}
\end{equation}
Because $V_{\alpha}^{*}(s)$ does not depend on the action, it can be
factored out of the expectation:
\begin{align}
&\exp
\left(
-\frac{V_{\alpha}^{*}(s)}{\alpha}
\right)
\E_{a\sim\mu_{\mathrm{mix}}(\cdot|s)}
\left[
\exp
\left(
\frac{Q(s,a)}{\alpha}
\right)
\right]
= 1-\gamma.
\label{eq:softv-factorized-proof}
\end{align}
Rearranging gives
\begin{equation}
\exp
\left(
-\frac{V_{\alpha}^{*}(s)}{\alpha}
\right)
=
\frac{1-\gamma}{
\E_{a\sim\mu_{\mathrm{mix}}(\cdot|s)}
\left[
\exp
\left(
\frac{Q(s,a)}{\alpha}
\right)
\right]}.
\end{equation}
Taking logarithms on both sides, we obtain
\begin{align}
V_{\alpha}^{*}(s)
={}&
\alpha
\log
\E_{a\sim\mu_{\mathrm{mix}}(\cdot|s)}
\left[
\exp
\left(
\frac{Q(s,a)}{\alpha}
\right)
\right]
- \alpha\log(1-\gamma),
\end{align}
which is a soft maximum over the $Q$ values of actions
represented by the source-target mixture. The additional term
$-\alpha\log(1-\gamma)$ is a state-independent offset introduced by
the coefficient $(1-\gamma)$ in the first term of
\eqref{eq:vloss}. Since this offset vanishes as
$\alpha\rightarrow0$, under standard boundedness conditions we have
$\lim_{\alpha\rightarrow0}
V_{\alpha}^{*}(s)
=
\max_{a\in
\operatorname{supp}\mu_{\mathrm{mix}}(\cdot|s)}
Q(s,a).$
This completes the proof.
\end{proof}

\section{Discussion} \label{app:discussion}
\subsection{Further corrected reward interpretation} \label{app:reward}
Because $\dsrc(s,a)/\dtar(s,a)\geq 0$, the quantity inside the logarithm is at least $1/2$, and therefore
$\rhat(s,a)-r(s,a)\leq\alpha\log 2$. The correction is positive when $\dtar(s,a)>\dsrc(s,a)$, zero when the two densities are equal, and negative when $\dsrc(s,a)>\dtar(s,a)$. Its maximum value, $\alpha\log 2$, is attained when $\dsrc(s,a)=0<\dtar(s,a)$. Thus, the correction favors state-action pairs that are more characteristic of the target data and penalizes those that occur more frequently in the source data. When $\dsrc(s,a)=\dtar(s,a)$, correction is zero, thus $\rhat(s,a)=r(s,a)$, which should be the case. 

When $\dtar(s,a)=0<\Mix(s,a)$, the state-action pair is supported only by the source dataset. In this case,  the ratio $\Mix(s,a)/\dtar(s,a)$ is infinite and hence $\rhat(s,a)=-\infty$, so any visitation distribution assigning positive mass to $(s,a)$ obtains an objective value of $-\infty$. This recovers the support restriction already imposed by the original term $D_{\mathrm{KL}}(d\|\dtar)$, which is infinite whenever $d$ places mass outside the support of $\dtar$.
\subsection{How AWR objective does policy regularization} \label{app:awr_reg}
Corollary~\ref{cor:awr} yields an advantage-weighted regression (AWR)
objective with weights
$\exp\big((Q(s,a)-V(s))/\alpha\big)$. AWR can be interpreted as the
solution to a policy-improvement problem that maximizes the expected
advantage while constraining the updated policy to remain close, in
KL divergence, to the sampling policy \citep{peng2019awr}. In our
setting, this sampling policy is the behavior policy induced by the
source-target mixture:
\begin{align}
\max_{\pi}\quad
&
\E_{\substack{s\sim d_{\mathrm{mix}}^{S}\\
a\sim\pi(\cdot|s)}}
\left[
Q(s,a)-V(s)
\right]
\notag\\
\text{s.t.}\quad
&
\E_{s\sim d_{\mathrm{mix}}^{S}}
\left[
D_{\mathrm{KL}}
\left(
\pi(\cdot|s)
\,\|\,\mu_{\mathrm{mix}}(\cdot|s)
\right)
\right]
\leq\epsilon.
\label{eq:awr-constrained}
\end{align}
The solution has the form
\[
\pi^{*}(a|s)
\propto
\mu_{\mathrm{mix}}(a|s)
\exp\left(
\frac{Q(s,a)-V(s)}{\alpha}
\right),
\]
which leads to the weighted behavior-cloning objective in
Corollary~\ref{cor:awr}. Consequently, AWR constrains the learned
policy to remain close to the mixture behavior distribution, rather
than specifically to the target-domain behavior distribution. Because
$\mu_{\mathrm{mix}}$ contains source-domain actions, the extracted
policy may still imitate actions that are well represented in the
source data but poorly supported, or even infeasible, under the target dynamics.
\begingroup
\subsection{Motivation and Ablation of the Practical Implementation}
\label{app:practical_approximations}

Our main optimization problem \eqref{eq:mix-dual} is convex in the space of $V$.
However, we parameterize $V$ with a neural network, which makes the optimization
over its parameters nonconvex. The practical modifications in
Section~\ref{sec:practical} address difficulties that arise when optimizing with
gradient descent, as in prior DICE-based work \citep{lee2021optidice,mao2024odice}.

\paragraph{Semi-gradient update.}
Semi-gradient updates are standard practice in RL. Holding $Q$ fixed in
\eqref{eq:vloss} avoids differentiating through the next-state value.
This update gives up the convergence guarantees of exact convex optimization.
\citet{mao2024odice} show that gradient conflicts can impair true-gradient DICE
and that semi-gradient updates can perform better in practice.

\paragraph{Initial-state replacement.}
With the semi-gradient update, suppose we retain $d_0$ in \eqref{eq:vloss}.
For fixed $Q$, the derivative of the statewise loss $\ell_s$ at a data state is
\[
\frac{\partial\ell_s}{\partial V(s)}
=(1-\gamma)d_0(s)
-d_{\mathrm{mix}}^{S}(s)
\E_{a\sim\mu_{\mathrm{mix}}(\cdot|s)}
\left[\exp\left(\frac{Q(s,a)-V(s)}{\alpha}\right)\right].
\]
At non-initial data states ($d_0(s)=0$ and $d_{\mathrm{mix}}^{S}(s)>0$),
this derivative is negative for every finite $V(s)$, so there is no finite
minimizer. The statewise loss approaches its infimum as $V(s)\to+\infty$,
making the $V$-step ill-posed. With the $d_{\mathrm{mix}}^{S}$ replacement,
the visitation factor cancels in the first-order condition. As shown in
Proposition~\ref{prop:softv}, the resulting minimizer
$V_{\alpha}^{*}(s)=\alpha\log\E_{a\sim\mu_{\mathrm{mix}}(\cdot|s)}
[\exp(Q(s,a)/\alpha)]-\alpha\log(1-\gamma)$ is finite at every data state.

\paragraph{Expectile loss.}
The gradient of \eqref{eq:vloss} contains an exponential term that can cause
exploding gradients, a known issue in DICE and offline RL
\citep{lee2021optidice,garg2023xql,sikchi2024dualrl}.
The expectile loss \eqref{eq:vlambda} uses a weighted squared error whose
gradient grows linearly with the residual. The exponential loss performs
worse than the expectile loss in our ablation below.

\paragraph{Target-behavior regularization.}
OTDF \citep{lyu2025otdf} also adds a regularization term to the policy-extraction
objective to address the source bias of AWR discussed in
Appendix~\ref{app:awr_reg}. OTDF uses a conditional variational autoencoder
(CVAE) to represent the target behavior policy. CrossDICE can also use a CVAE
in place of flow matching. The regularizer in \eqref{eq:actor} can be interpreted
as a Lagrangian relaxation of the constraint
$\E_{s\sim d_{\mathrm{mix}}^{S}}[
D_{\mathrm{KL}}(\piTar(\cdot|s)\,\|\,\pi(\cdot|s))]\leq\epsilon$.
With exact correction estimation, AWR can recover the optimal policy $\pi^*$.
In the ideal constrained formulation, this policy remains optimal whenever
the constraint is sufficiently loose to admit $\pi^*$.

\paragraph{Ablation of the value-learning modifications.}
Table~\ref{tab:approximation_ablation} compares the total scores of the
CrossDICE variants and the best baseline for each shift
(Tables~\ref{tab:gravity_shift} and~\ref{tab:kinematic_shift}).
Using the exponential objective with true-gradient updates performs
substantially worse than the best baseline. Using semi-gradient updates with
$d_0$ further reduces performance on both gravity and kinematic shifts. This
variant has the ill-posed $V$-step described above. Replacing $d_0$ with
$d_{\mathrm{mix}}^{S}$ improves performance on both shifts, and using the
expectile loss in full CrossDICE yields the highest total scores.

\begin{table}[htbp]
\centering
\caption{\textbf{Ablation of the practical value-learning modifications.}
We report total normalized scores across tasks for each dynamics shift.}
\label{tab:approximation_ablation}
\begin{tabular}{@{}lrr@{}}
\toprule
Variant & Gravity & Kinematics \\
\midrule
Exponential loss + true gradient + $d_0$ & 811.2 & 1230.2 \\
Exponential loss + semi-gradient + $d_0$ & 630.3 & 938.8 \\
Exponential loss + semi-gradient + $d_{\mathrm{mix}}^{S}$ & 906.6 & 1474.4 \\
CrossDICE & \textbf{1873.3} & \textbf{1870.2} \\
Best baseline (OTDF / MOBODY) & 1160.7 & 1557.4 \\
\bottomrule
\end{tabular}
\end{table}
\endgroup
\section{Experiment Setup}\label{app:exp_setup}
\definecolor{codegreen}{rgb}{0,0.6,0}
\definecolor{codegray}{rgb}{0.5,0.5,0.5}
\definecolor{codepurple}{rgb}{0.58,0,0.82}
\definecolor{backcolour}{rgb}{0.95,0.95,0.92}
\lstdefinestyle{xmlenv}{
    backgroundcolor=\color{backcolour},
    commentstyle=\color{codegreen},
    keywordstyle=\color{blue},
    numberstyle=\tiny\color{codegray},
    stringstyle=\color{codepurple},
    basicstyle=\ttfamily\footnotesize,
    breakatwhitespace=false,
    breaklines=true,
    keepspaces=false,
    numbers=none,
    showspaces=false,
    showstringspaces=false,
    showtabs=false,
    tabsize=2,
    frame=single,
    rulecolor=\color{codegray},
    aboveskip=4pt,
    belowskip=4pt,
    morestring=[b]",
    morecomment=[l]{\#},
    morekeywords={option, gravity, timestep, joint, axis, damping,
        name, pos, range, stiffness, type, geom, conaffinity, condim,
        density, friction, margin, rgba},
}
This section provides a detailed description of the environments,
datasets, and evaluation protocol used in
Section~\ref{sec:experiments}. We first describe the source and
target environments together with their offline datasets, then detail
the XML modifications that induce each dynamics shift, and finally
present the evaluation metric and protocol. Throughout, we follow the
cross-domain evaluation protocols of the OTDF benchmark
\citep{lyu2025otdf} and the ODRL benchmark \citep{lyu2024odrl} in the
fully offline (\emph{offline--offline}) mode: the agent is given a
static source dataset $\Dsrc$ and a static target dataset $\Dtar$, it
never interacts with either domain during training, and only the
final policy is executed in the target environment for evaluation.

\subsection{Source Environments and Datasets}\label{app:source_env}
We conduct our experiments on four MuJoCo locomotion environments:
HalfCheetah, Hopper, Walker2d, and Ant. The source domain is the
unmodified environment, and the source datasets are the standard D4RL
MuJoCo \texttt{-v2} datasets \citep{fu2020d4rl}, which provide three
quality levels for each environment. The \emph{medium} datasets
contain $10^6$ transitions collected by an early-stopped SAC policy;
the \emph{medium-replay} datasets contain the replay buffer of an
agent trained to medium performance and are considerably smaller
(roughly $0.2$--$0.4\times10^6$ transitions depending on the task);
and the \emph{medium-expert} datasets combine medium and expert data
in equal proportion (roughly $2\times10^6$ transitions).

\subsection{Target Environments and Datasets}\label{app:target_env}
Each target domain is obtained by editing physical parameters in the
XML file of the corresponding source environment. Every modification
preserves the state space, the action space, and the reward function,
so the two domains differ only in their transition dynamics, matching
the cross-domain setting formalized in the main text. We consider two
complementary experimental settings.

\paragraph{OTDF-style setting (Section~\ref{sec:main-results}).}
The target domains exhibit gravity or kinematic shifts, detailed
below. The target datasets are those released with the OTDF benchmark
\citep{lyu2025otdf}, collected by SAC-trained policies in the
modified environments following a procedure similar to D4RL. Each
dataset contains only five trajectories, i.e., 5{,}000 transitions,
to reflect the scarcity of target-domain data. Three quality levels
are considered: the \emph{expert} datasets are collected by the final
checkpoint of the trained policy, the \emph{medium} datasets by a
checkpoint reaching roughly one half to one third of expert
performance, and the \emph{medium-expert} datasets combine two medium
and three expert trajectories.

\paragraph{ODRL varying-level setting (Section~\ref{sec:varying-shift}).}
The target domains exhibit gravity or friction shifts whose
magnitudes are scaled by a shift level $\eta\in\{0.1,0.5,2.0,5.0\}$.
Following the protocol of MOBODY \citep{guo2026mobody}, we use
medium-quality data in both domains: the source dataset is the
corresponding D4RL medium dataset ($10^6$ transitions), and the
target dataset is the medium dataset released with ODRL
\citep{lyu2024odrl}, collected by an SAC behavior policy tuned to
about $50\%$ of expert performance and again containing 5{,}000
transitions.

Table~\ref{tab:app_eval_settings} summarizes the resulting evaluation
matrix. In the OTDF-style setting, crossing the four tasks with three
source qualities and three target qualities yields
$4\times3\times3=36$ evaluation settings per dynamics-shift type:
36 gravity-shift settings (Table~\ref{tab:gravity_shift}) and 36
kinematic-shift settings (Appendix~\ref{app:add_res}). The
varying-level setting crosses the four tasks with two shift types and
four shift levels, yielding the $4\times2\times4=32$ settings of
Table~\ref{tab:dynamics_shift}.

\begin{table}[ht]
\centering
\caption{\textbf{Evaluation-settings matrix.} Abbrev.: m=medium,
mr=medium-replay, me=medium-expert, e=expert. Source and target
qualities are fully crossed within each row.}
\label{tab:app_eval_settings}
\begin{tabular}{@{}llcccc@{}}
\toprule
Setting & Shift type & Levels & Source quality & Target quality & \#Settings \\
\midrule
\multirow{2}{*}{OTDF-style (main)} & Gravity & $0.5$ & \{m, mr, me\} & \{m, me, e\} & 36 \\
 & Kinematic & fixed & \{m, mr, me\} & \{m, me, e\} & 36 \\
\midrule
\multirow{2}{*}{ODRL varying-level} & Gravity & $\{0.1, 0.5, 2.0, 5.0\}$ & m & m & 16 \\
 & Friction & $\{0.1, 0.5, 2.0, 5.0\}$ & m & m & 16 \\
\bottomrule
\end{tabular}
\end{table}

\subsection{Gravity Shift Tasks}\label{app:gravity_tasks}
Gravity shifts are introduced by editing the \texttt{gravity}
attribute in the environment XML files, changing the magnitude of the
gravitational acceleration while keeping its direction fixed at the
MuJoCo default. In the OTDF-style setting, the target-domain gravity
is set to $50\%$ of the source-domain value, i.e.,
$g_{\mathrm{tar}}=0.5\,g_{\mathrm{src}}=-4.905\,\mathrm{m/s^2}$.

\paragraph{\textit{halfcheetah / hopper / walker2d / ant-gravity:}}
The modification of the XML file gives:
\begin{lstlisting}[style=xmlenv]
# gravity
<option gravity="0 0 -4.905" timestep="0.01"/>
\end{lstlisting}
In the varying-level setting, the target gravity is instead scaled at
four levels, $g_{\mathrm{tar}}=\eta\,g_{\mathrm{src}}$ with
$\eta\in\{0.1,0.5,2.0,5.0\}$; for example, $\eta=0.1$ yields
\texttt{gravity="0 0 -0.981"} and $\eta=5.0$ yields
\texttt{gravity="0 0 -49.05"}. Levels below one correspond to weaker
gravity than the source domain and levels above one to stronger
gravity; level $\eta=0.5$ coincides with the OTDF-style configuration
above. Task names follow the ODRL convention
\texttt{[env]-gravity-[level]}, e.g., \texttt{ant-gravity-2.0}
denotes an Ant target domain whose gravity magnitude is $2.0$ times
that of the source domain.

\subsection{Kinematic Shift Tasks}\label{app:kinematic_tasks}
The kinematic shift emulates mechanical failures (broken joints) by
restricting the rotation ranges of selected joints, which changes the
feasible motion patterns of the robot without altering the state or
action spaces. The modifications occur at different parts of each
robot, detailed below:
\begin{itemize}
    \item \textbf{HalfCheetah-kinematic}: the rotation range of the
    joint on the thigh of the back leg is restricted from
    $[-0.52, 1.05]$ to $[-0.0052, 0.0105]$, rendering the hind leg
    effectively broken.
\begin{lstlisting}[style=xmlenv]
# back thigh joint
<joint axis="0 1 0" damping="6" name="bthigh" pos="0 0 0" range="-.0052 .0105" stiffness="240" type="hinge"/>
\end{lstlisting}
    \item \textbf{Hopper-kinematic}: the rotation range of the thigh
    joint is restricted from $[-150, 0]$ to $[-0.150, 0]$ and that of
    the foot joint from $[-45, 45]$ to $[-18, 18]$.
\begin{lstlisting}[style=xmlenv]
# thigh joint
<joint axis="0 -1 0" name="thigh_joint" pos="0 0 1.05" range="-0.150 0" type="hinge"/>
# foot joint
<joint axis="0 -1 0" name="foot_joint" pos="0 0 0.1" range="-18 18" type="hinge"/>
\end{lstlisting}
    \item \textbf{Walker2d-kinematic}: the rotation range of the foot
    joint on the right leg is restricted from $[-45, 45]$ to
    $[-0.45, 0.45]$, limiting normal walking motion.
\begin{lstlisting}[style=xmlenv]
# right foot joint
<joint axis="0 -1 0" name="foot_joint" pos="0 0 0.1" range="-0.45 0.45" type="hinge"/>
\end{lstlisting}
    \item \textbf{Ant-kinematic}: the rotation ranges of the hip
    joints on the two front legs are restricted from $[-30, 30]$ to
    $[-0.30, 0.30]$, hindering multidirectional locomotion.
\begin{lstlisting}[style=xmlenv]
# hip joints of the front legs
<joint axis="0 0 1" name="hip_1" pos="0.0 0.0 0.0" range="-0.30 0.30" type="hinge"/>
<joint axis="0 0 1" name="hip_2" pos="0.0 0.0 0.0" range="-0.30 0.30" type="hinge"/>
\end{lstlisting}
\end{itemize}

\subsection{Friction Shift Tasks}\label{app:friction_tasks}
The friction shift is introduced by modifying the \texttt{friction}
attributes of the geom elements in each environment. MuJoCo
represents contact friction with sliding, torsional, and rolling
components, and all components are scaled to $\eta$ times the values
used in the source domain, with $\eta\in\{0.1,0.5,2.0,5.0\}$; task
names follow the convention \texttt{[env]-friction-[level]}.

\paragraph{\textit{halfcheetah / hopper / walker2d / ant-friction:}}
The corresponding XML files are modified accordingly; for example,
the floor geom of Ant at level $\eta=0.5$ becomes:
\begin{lstlisting}[style=xmlenv]
<geom conaffinity="0" condim="3" density="5.0" friction="0.5 0.25 0.25" margin="0.01" rgba="0.8 0.6 0.4 1"/>
\end{lstlisting}

\subsection{Evaluation Metric and Protocol}\label{app:eval_metric}
To evaluate the adaptation performance of the learned policy in the
target domain, we use the \emph{normalized score} (NS) metric
\citep{fu2020d4rl,lyu2025otdf}, as defined in
Section~\ref{sec:main-results}:
\[
\mathrm{NS} \;=\; 100\times\frac{R-R_r}{R_e-R_r},
\]
where $R$, $R_e$, and $R_r$ denote the returns of the learned,
expert, and random policies in the target domain, respectively.
Table~\ref{tab:app_ref_scores} lists the reference scores of the
OTDF-style tasks, and Table~\ref{tab:app_ref_scores_levels} lists the
level-specific expert reference scores of the varying-level tasks;
the random reference score $R_r$ is shared across shift types and
levels of the same task.

All methods are trained for $10^6$ gradient steps. The learned policy
is evaluated over 10 episodes in the target environment, and we
report the mean and standard deviation of the normalized score across
five random seeds in the OTDF-style setting and three random seeds in
the varying-level setting. Baseline scores in
Table~\ref{tab:gravity_shift} are taken from \citet{lyu2025otdf},
except for MOBODY, which we run and tune following
\citet{guo2026mobody}; baseline scores in
Table~\ref{tab:dynamics_shift} are taken from \citet{guo2026mobody},
except for OTDF, which we run and tune following \citet{lyu2025otdf}.

\begin{table}[ht]
\centering
\caption{\textbf{Reference scores of the OTDF-style tasks.} $R_r$
denotes the return of the random policy in the target domain, and
$R_e$ denotes the return of the expert policy in the target domain.
The reference scores are used to compute the normalized score for
evaluating the learned policies.}
\label{tab:app_ref_scores}
\resizebox{0.6\textwidth}{!}{%
\begin{tabular}{@{}llcc@{}}
\toprule
Environment & Dynamics shift type & Reference score $R_r$ & Reference score $R_e$ \\ \midrule
HalfCheetah & Gravity   & $-280.18$ & $9509.15$ \\
Hopper      & Gravity   & $-26.34$  & $3234.30$ \\
Walker2d    & Gravity   & $10.08$   & $5194.71$ \\
Ant         & Gravity   & $-325.60$ & $4317.07$ \\
HalfCheetah & Kinematic & $-280.18$ & $7065.03$ \\
Hopper      & Kinematic & $-26.34$  & $2842.73$ \\
Walker2d    & Kinematic & $10.08$   & $3257.51$ \\
Ant         & Kinematic & $-325.60$ & $5122.57$ \\ \bottomrule
\end{tabular}
}
\end{table}

\begin{table}[ht]
\centering
\caption{\textbf{Expert reference scores $R_e$ of the varying-level
tasks.} Each column corresponds to a gravity or friction shift level
$\eta$; the random reference scores $R_r$ coincide with those in
Table~\ref{tab:app_ref_scores}.}
\label{tab:app_ref_scores_levels}
\begin{tabular}{@{}lcccccccc@{}}
\toprule
 & \multicolumn{4}{c}{Gravity} & \multicolumn{4}{c}{Friction} \\
\cmidrule(lr){2-5}\cmidrule(lr){6-9}
Environment & $0.1$ & $0.5$ & $2.0$ & $5.0$ & $0.1$ & $0.5$ & $2.0$ & $5.0$ \\
\midrule
HalfCheetah & $2466.85$ & $9509.15$ & $9509.15$ & $3756.24$ & $41696.55$ & $7357.07$ & $11255.97$ & $10199.33$ \\
Hopper      & $3234.30$ & $3234.30$ & $3234.30$ & $3234.30$ & $3234.30$  & $3234.30$ & $3234.30$  & $3234.30$ \\
Walker2d    & $2074.90$ & $5194.71$ & $5056.45$ & $3665.39$ & $3360.18$  & $4229.35$ & $5180.04$  & $4988.84$ \\
Ant         & $2782.10$ & $4317.07$ & $6705.12$ & $6226.89$ & $7938.96$  & $8301.34$ & $5167.38$  & $4545.02$ \\
\bottomrule
\end{tabular}
\end{table}

\section{Implementation Details}\label{app:algo_details}
\subsection{CrossDICE}
Our method is implemented in JAX version 0.5.3 (with CUDA 12 capabilities). We conduct our experiments using a computing cluster with 8 NVIDIA RTX 3090 GPUs. For each CrossDICE run, five distinct training seeds are processed simultaneously on a shared hardware set comprising a single GPU, 32 CPU cores, and 128 GB of RAM. We train CrossDICE for one million gradient steps and evaluate it on target environment every 5,000 steps.

Our implementation builds upon the official implementations of IQL \citep{kostrikov2022iql} and f-DVL \citep{sikchi2024dualrl}. We retain their network architectures and most default hyperparameters, which are summarized in Table~\ref{tab:params}. Rather than tuning $\alpha$ in \eqref{eq:target-primal} like prior DICE works, we fix it by matching the AWR inverse temperature used in IQL and prior IQL-based cross-domain methods. Since our policy-extraction weights take the form $\exp\big((Q-V)/\alpha\big)$, an inverse temperature of $3$ corresponds to $\alpha=1/3$. We therefore use $\alpha=1/3$ in all experiments. To stabilize discriminator training under the source-target dataset imbalance, we apply a gradient penalty following \citet{orsini2021what}. Following DARA \citep{liu2022dara}, we clip the corrected reward $\rhat(s,a)$ to $[-10,10]$. We also clip the estimated transition importance weight $w(s,a,s')$ to $[10^{-5},1]$, following H2O \citep{niu2022h2o} which improves numerical stability. For the target-behavior regularization coefficient, we use $\beta=3$ for most tasks and $\beta=0.3$ for HalfCheetah, where the smaller value yields better performance. We further provide an ablation study of $\beta$ in Appendix~\ref{app:beta_ablation} to justify these choices.
\begin{table}[ht]
\centering
\caption{Hyperparameters of ReDICE}
\label{tab:params}
\begin{tabular}{ccc} 
\toprule
\textbf{Type}                 & \textbf{Hyperparameter}                                                  & \textbf{Value}           \\ 
\hline
\textbf{Shared}        
                     &Expectile parameter $\tau$  & 0.7 \\
                     &Inverse temperature $\frac{1}{\alpha}$ & 3 \\
                    & Network Size                                                    & {[}256, 256]    \\
                     & Learning Rate                                                   & 3e-4            \\
                     & Batch Size                                                      & 512             \\
                     & Optimizer                                                       & Adam            \\
\hline
\textbf{Discriminator}       
                     & Activation Function                                             & Sigmoid            \\
                     & Training Length                                                 & 3000            \\
                     & Gradient Penalty Weight                                                      & 10             \\ 
\hline
\textbf{Actor}             
                     & Activation Function                                             & ReLU            \\
                     & Training Length                                                 & 1M steps        \\
                     & LR decay schedule                                               & cosine          \\ 
\hline
\textbf{Critic}      & Activation Function                                             & ReLU            \\
                     & Training Length                                                 & 1M steps        \\
                     & Soft Target Update Rate                                         & 0.005           \\
                     & Discount Factor $\gamma$                                        & 0.99            \\
\hline
\textbf{Flow behavior policy}      & Activation Function                                             & ReLU            \\
                     & Training Length                                                 & 1M steps        \\
                     & Flow steps $M$                                         & 10          \\
\bottomrule
\end{tabular}
\end{table}

\subsection{Baselines}\label{app:baseline_impl}
We compare CrossDICE against mixed-data IQL and six cross-domain
offline RL baselines: DARA, BOSA, SRPO, IGDF, OTDF, and MOBODY. As
stated in Section~\ref{sec:main-results}, we do not re-implement the
baselines whose scores are quoted from prior evaluations. For the
OTDF-style benchmark (Table~\ref{tab:gravity_shift}), the scores of
IQL, DARA, BOSA, SRPO, IGDF, and OTDF are taken from
\citet{lyu2025otdf}, whose evaluation implements every method on the
ODRL codebase \citep{lyu2024odrl} with per-task hyperparameter
tuning; since MOBODY is not included in that evaluation, we run it
ourselves. For the varying-level setting
(Table~\ref{tab:dynamics_shift}), the scores of BOSA, IQL, DARA,
SRPO, and MOBODY are taken from \citet{guo2026mobody}, whose
evaluation likewise builds on the ODRL codebase; since OTDF is not
included there, we run it ourselves. Below we briefly describe each
baseline and the implementation underlying its reported scores;
Table~\ref{tab:app_baseline_hparams} summarizes the corresponding
hyperparameters. All hyperparameter symbols in this subsection are
local to the baseline being described and are unrelated to the
notation used for CrossDICE in the main text.

\paragraph{IQL.}
Implicit Q-learning \citep{kostrikov2022iql} is an in-sample offline
RL method that learns a state-value function by expectile regression,
\begin{align*}
\mathcal{L}_V
&=\E_{(s,a)\sim\Dsrc\cup\Dtar}
\bigl[L_2^{\tau}\bigl(Q_{\theta'}(s,a)-V_{\psi}(s)\bigr)\bigr],
\qquad
L_2^{\tau}(u)=\lvert\tau-\mathbf{1}(u<0)\rvert\,u^{2},
\end{align*}
where $\theta'$ denotes the target-network parameters and $\tau$ is
the expectile parameter, fits $Q_{\theta}$ to the TD target
$r+\gamma V_{\psi}(s')$ by regression, and extracts the policy by
advantage-weighted regression,
\begin{align*}
\mathcal{L}_{\pi}
=\E_{(s,a)\sim\Dsrc\cup\Dtar}
\bigl[\exp\bigl(\beta_{\mathrm{IQL}}\,A(s,a)\bigr)\log\pi_{\phi}(a|s)\bigr],
\qquad
A(s,a)=Q_{\theta}(s,a)-V_{\psi}(s),
\end{align*}
with inverse temperature $\beta_{\mathrm{IQL}}$. In the cross-domain
evaluations above, IQL is trained directly on the merged source and
target datasets with symmetric mini-batch sampling from the two
datasets and no dynamics correction, and thus serves as a
no-adaptation reference.

\paragraph{DARA.}
DARA \citep{liu2022dara} is the offline instantiation of
dynamics-aware reward augmentation \citep{eysenbach2021darc}. It
trains a pair of domain classifiers,
$q_{\theta_{\mathrm{sas}}}(\mathrm{tar}\,|\,s,a,s')$ and
$q_{\theta_{\mathrm{sa}}}(\mathrm{tar}\,|\,s,a)$, by binary
cross-entropy to discriminate target from source transitions, and
relabels source rewards with the classifier-based dynamics-gap
penalty
\begin{align*}
\hat{r}_{\mathrm{DARA}} = r-\lambda\,\Delta r,
\qquad
\Delta r(s,a,s')
=-\log\!\left(
\frac{q_{\theta_{\mathrm{sas}}}(\mathrm{tar}\,|\,s,a,s')\;
      q_{\theta_{\mathrm{sa}}}(\mathrm{src}\,|\,s,a)}
     {q_{\theta_{\mathrm{sas}}}(\mathrm{src}\,|\,s,a,s')\;
      q_{\theta_{\mathrm{sa}}}(\mathrm{tar}\,|\,s,a)}
\right),
\end{align*}
where $\lambda$ controls the penalty strength and $\Delta r$ is
clipped to $[-10,10]$ for stability; the relabeled data are then
consumed by an IQL backbone. The ODRL implementation is used.

\paragraph{BOSA.}
BOSA \citep{liu2024bosa} imposes support constraints on both value
and policy learning. The critics mask Bellman targets whenever a CVAE
model $\hat{P}_{\mathrm{tar}}$ of the target dynamics assigns the
transition a likelihood below a threshold $\epsilon$,
\begin{align*}
\mathcal{L}_{\mathrm{critic}}
=\E_{(s,a)\sim\Dsrc}\bigl[Q_{\theta}(s,a)\bigr]
+\E_{(s,a,r,s')\sim\Dsrc\cup\Dtar}
\Bigl[\mathbf{1}\bigl(\hat{P}_{\mathrm{tar}}(s'|s,a)>\epsilon\bigr)
\bigl(Q_{\theta}(s,a)-y\bigr)^{2}\Bigr],
\end{align*}
and the actor maximizes value subject to a support constraint under a
CVAE behavior model $\hat{\pi}_{\mathrm{mix}}$ fit to the mixed
dataset,
\begin{align*}
\max_{\phi}\;
\E_{s\sim\Dsrc\cup\Dtar,\,a\sim\pi_{\phi}(\cdot|s)}
\bigl[Q_{\theta}(s,a)\bigr]
\quad\text{s.t.}\quad
\E_{s\sim\Dsrc\cup\Dtar}
\bigl[\hat{\pi}_{\mathrm{mix}}\bigl(\pi_{\phi}(s)|s\bigr)\bigr]
>\epsilon'.
\end{align*}
In the practical algorithm, the two constraints are relaxed into
Lagrangian penalties with coefficients
$\lambda_{\mathrm{policy}}$ and $\lambda_{\mathrm{transition}}$, and
the first term of $\mathcal{L}_{\mathrm{critic}}$ is scaled by the
value weight $\omega$. As no official code is available, the ODRL
implementation is used.

\paragraph{SRPO.}
SRPO \citep{xue2023srpo} builds on the observation that optimal
policies under related dynamics often induce similar stationary state
distributions, and constrains the stationary distribution $d_{\pi}$
of the learned policy to remain close to the optimal state
distribution $\zeta$ under the alternate dynamics,
$D_{\mathrm{KL}}\bigl(d_{\pi}\,\|\,\zeta\bigr)<\epsilon$. The
Lagrangian relaxation adds the log density ratio to the reward. In
practice, transitions from the mixed dataset are ranked by estimated
state value, the top fraction $\rho$ is labeled as real, a state
discriminator $D_{\delta}(s)$ is trained on the two groups, and the
reward is augmented as
\begin{align*}
\hat{r}_{\mathrm{SRPO}}
= r+\lambda\,\frac{D_{\delta}(s)}{1-D_{\delta}(s)},
\end{align*}
where $\lambda$ is the reward coefficient.

\paragraph{IGDF.}
IGDF \citep{wen2024igdf} learns a contrastive score that measures the
consistency of a transition with the target dynamics,
\begin{align*}
h(s,a,s')=\exp\bigl(\phi(s,a)^{\top}\psi(s')\bigr),
\end{align*}
where the encoders $\phi$ and $\psi$ map state-action pairs and next
states to representations of a common dimension, and are trained by
an InfoNCE objective with positive next states from $\Dtar$ and
negative next states from $\Dsrc$. Only the top $\xi\%$ of source
transitions, weighted by the score, are admitted into critic training
on top of an IQL backbone,
\begin{align*}
\mathcal{L}_{\mathrm{critic}}
=\tfrac{1}{2}\,\E_{\Dtar}
\bigl[(Q_{\theta}-\mathcal{T}Q_{\theta})^{2}\bigr]
+\tfrac{1}{2}\,\alpha\,
\E_{(s,a,s')\sim\Dsrc}
\Bigl[\mathbf{1}\bigl(h(s,a,s')>h_{\xi\%}\bigr)\,h(s,a,s')\,
(Q_{\theta}-\mathcal{T}Q_{\theta})^{2}\Bigr],
\end{align*}
where $h_{\xi\%}$ is the $\xi$-th percentile threshold and $\alpha$
is the importance coefficient of the source-domain loss. The official
implementation is used.

\paragraph{OTDF.}
OTDF \citep{lyu2025otdf} solves an optimal-transport (OT) problem
between the source and target datasets and scores every source
transition $u=(s,a,s')\in\Dsrc$ by its alignment with the target
data,
\begin{align*}
d(u)=-\sum\nolimits_{t'=1}^{|\Dtar|}C\bigl(u,u'_{t'}\bigr)\,
\mu^{*}_{u,t'},
\end{align*}
where $C$ is the OT cost function and $\mu^{*}$ the optimal transport
plan. The top $\xi\%$ best-aligned source transitions are retained
with deviation-based weights in the critic loss,
\begin{align*}
\mathcal{L}_{Q}
=\E_{\Dtar}\bigl[(Q_{\theta}-y)^{2}\bigr]
+\E_{(s,a,s',r,d)\sim\Dsrc}
\Bigl[\exp(\hat{d})\,\mathbf{1}\bigl(d>d_{\xi\%}\bigr)
(Q_{\theta}-y)^{2}\Bigr],
\end{align*}
where $y=r+\gamma V_{\psi}(s')$ and $\hat{d}$ is the min--max
normalized deviation, and advantage-weighted policy extraction is
augmented with a CVAE-based target-support regularizer,
\begin{align*}
\mathcal{L}_{\pi}
=\E_{(s,a)}\bigl[\exp(\beta_{\mathrm{IQL}}A)\log\pi_{\phi}(a|s)\bigr]
-\beta\,\E_{s}\Bigl[\log\sum\nolimits_{i=1}^{M}
\hat{\pi}^{\,i}_{\mathrm{tar}}\bigl(\pi(\cdot|s)|s\bigr)\Bigr],
\end{align*}
where $\hat{\pi}^{\,i}_{\mathrm{tar}}$ denotes the CVAE behavior
model of the target data evaluated at $M$ sampled latent variables
and $\beta$ is the policy coefficient. For the varying-level setting,
where OTDF is not covered by \citet{guo2026mobody}, we run its
official implementation with IQL as the backbone and tune the the policy coefficient $\beta$
following the recommendations of the original paper.

\paragraph{MOBODY.}
MOBODY \citep{guo2026mobody} is a model-based method that learns
target-domain dynamics with latent representations shared across both
domains: a state encoder $\phi_{E}$, domain-specific state-action
encoders $\psi_{\mathrm{src}},\psi_{\mathrm{tar}}$, and a shared
transition network $\phi_{T}$ are trained jointly with a learned
reward model by
\begin{align*}
\min\;
\E_{\Dsrc}\bigl[L^{\mathrm{src}}_{\mathrm{dyn}}\bigr]
+\E_{\Dtar}\bigl[L^{\mathrm{tar}}_{\mathrm{dyn}}\bigr]
+\E_{\Dsrc\cup\Dtar}
\bigl[L_{\mathrm{reward}}
+\lambda_{\mathrm{rep}}\bigl(L_{\mathrm{cycle}}+L_{\mathrm{rep}}\bigr)\bigr],
\end{align*}
where the transition losses fit predicted next states, the cycle and
encoder losses shape the latent representation, and
$\lambda_{\mathrm{rep}}$ weights the representation terms. Training
is augmented with short rollouts of the learned target dynamics whose
rewards are penalized by model uncertainty,
\begin{align*}
\tilde{r}(s,a,s')=\hat{r}(s,a,s')-\beta\,u(s,a),
\end{align*}
with uncertainty estimate $u(s,a)$ and penalty coefficient $\beta$,
while source rewards are additionally corrected by DARA-style
classifiers with coefficient $\lambda$. The policy is extracted with
target-Q-weighted behavior cloning,
\begin{align*}
\min_{\pi}\;
-\E_{\mathcal{D}_{\mathrm{enh}}}
\bigl[\lambda_{Q}\,Q(s,\pi(s))\bigr]
+\E_{\Dsrc\cup\Dtar}
\left[\exp\!\left(
\frac{Q(s,\pi(s))}{\frac{1}{N}\sum_{i}\lvert Q(s_{i},\pi(s_{i}))\rvert}
\right)\bigl(\pi(s)-a\bigr)^{2}\right],
\qquad
\lambda_{Q}=\frac{\alpha}{\frac{1}{N}\sum_{i}\lvert Q(s_{i},a_{i})\rvert},
\end{align*}
where $\mathcal{D}_{\mathrm{enh}}$ merges the corrected source data,
the target data, and the model rollouts, and $\alpha$ balances the
Q-maximization and behavior-cloning terms. For the OTDF-style
benchmark, where MOBODY is not covered by \citet{lyu2025otdf}, we run
its official implementation and tune the behavior-cloning
weight $\alpha$ over the search ranges recommended in the original paper.

\paragraph{Hyperparameter setup.}
Table~\ref{tab:app_baseline_hparams} lists the hyperparameter
configurations. IQL, DARA, and BOSA use a unified, fixed set of
hyperparameters across all tasks. For SRPO, the reward coefficient
$\lambda$ is swept over $\{0.1,0.3\}$; for IGDF, the data-selection
ratio is fixed to $\xi\%=75\%$ and the representation dimension is
tuned over $\{16,64\}$; for OTDF, $\xi\%=80\%$ is fixed and
$\beta\in\{0.1,0.5\}$ is chosen per task; for MOBODY, the behavior-cloning weight are tuned
per task over the ranges shown, with the best configuration reported.

\begin{table}[ht]
\centering
\caption{\textbf{Hyperparameters of the baseline methods.} Shared
settings apply to all methods. Values follow the ODRL benchmark
configurations \citep{lyu2024odrl} adopted in the evaluations of
\citet{lyu2025otdf} and \citet{guo2026mobody}; entries in braces are
per-task search ranges.}
\label{tab:app_baseline_hparams}
\begin{tabular}{lr}
\toprule
\textbf{Hyperparameter} & \textbf{Value} \\
\midrule
\textbf{Shared} & \\
\quad Actor network & (256, 256) \\
\quad Critic network & (256, 256) \\
\quad Learning rate & $3\times10^{-4}$ \\
\quad Optimizer & Adam \\
\quad Discount factor & 0.99 \\
\quad Nonlinearity & ReLU \\
\quad Target update rate & $5\times10^{-3}$ \\
\midrule
\textbf{IQL} & \\
\quad Inverse temperature $\beta_{\mathrm{IQL}}$ & 3.0 \\
\quad Expectile parameter $\tau$ & 0.7 \\
\midrule
\textbf{DARA} & \\
\quad Classifier network & (256, 256) \\
\quad Reward penalty coefficient $\lambda$ & 0.1 \\
\quad Penalty clip range & $[-10, 10]$ \\
\midrule
\textbf{BOSA} & \\
\quad Policy regularization coefficient $\lambda_{\mathrm{policy}}$ & 0.1 \\
\quad Transition coefficient $\lambda_{\mathrm{transition}}$ & 0.1 \\
\quad Threshold parameters $\epsilon,\epsilon'$ & $\log(0.01)$ \\
\quad Value weight $\omega$ & 0.1 \\
\quad CVAE ensemble size (dynamics model) & 5 \\
\midrule
\textbf{SRPO} & \\
\quad Discriminator network & (256, 256) \\
\quad Data selection ratio $\rho$ & 0.5 \\
\quad Reward coefficient $\lambda$ & $\{0.1, 0.3\}$ \\
\midrule
\textbf{IGDF} & \\
\quad Contrastive encoder network & (256, 256) \\
\quad Representation dimension & $\{16, 64\}$ \\
\quad Encoder pretraining steps & 7000 \\
\quad Importance coefficient $\alpha$ & 1.0 \\
\quad Data selection ratio $\xi\%$ & 75\% \\
\midrule
\textbf{OTDF} & \\
\quad CVAE training steps & 10000 \\
\quad CVAE learning rate & 0.001 \\
\quad Number of sampled latent variables $M$ & 10 \\
\quad Std.\ of the Gaussian distribution & $\sqrt{0.1}$ \\
\quad OT cost function $C$ & cosine \\
\quad Data selection ratio $\xi\%$ & 80\% \\
\quad Policy coefficient $\beta$ & $\{0.1, 0.5\}$ \\
\midrule
\textbf{MOBODY} & \\
\quad Latent dimension & 16 \\
\quad State encoder & (256, 256) \\
\quad State-action encoder & (32) \\
\quad Transition network & (256, 256) \\
\quad Representation penalty $\lambda_{\mathrm{rep}}$ & 1 \\
\quad Rollout length & $1$ \\
\quad Uncertainty reward penalty $\beta$ & $5$ \\
\quad Q-weighted behavior-cloning weight $\alpha$ & $\{0.05, 0.1, 1\}$ \\
\quad Classifier network & (256, 256) \\
\quad Reward penalty coefficient $\lambda$ & 0.1 \\
\bottomrule
\end{tabular}
\end{table}

\section{Additional Results}\label{app:add_res}
\subsection{$\beta$ Ablation} \label{app:beta_ablation}
\begin{figure*}[h]
    \centering
    \includegraphics[width=0.24\linewidth]{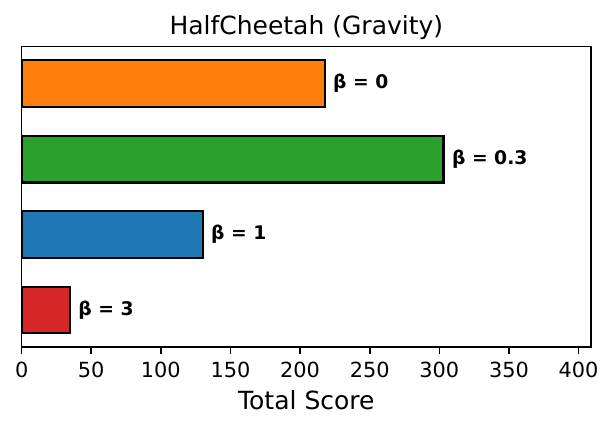}
    \includegraphics[width=0.24\linewidth]{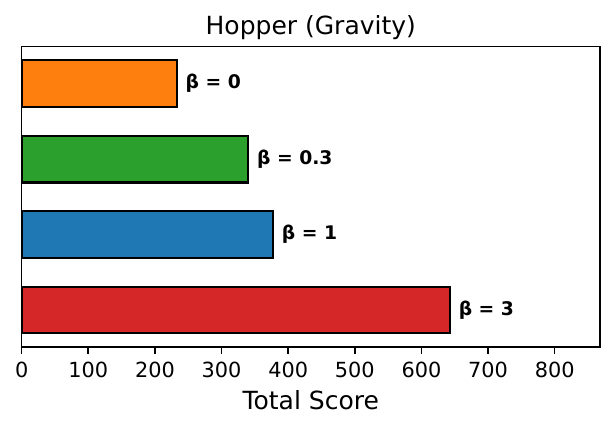}
    \includegraphics[width=0.24\linewidth]{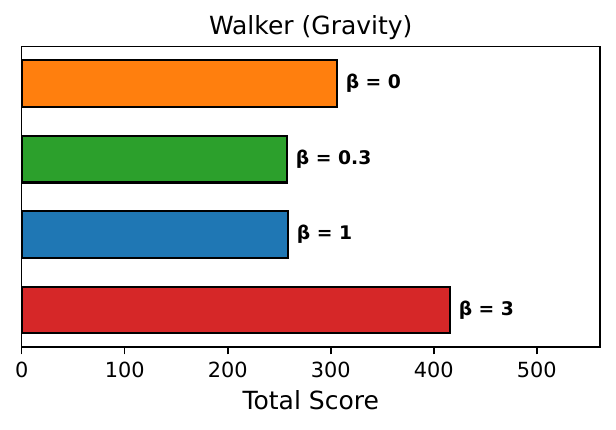}
    \includegraphics[width=0.24\linewidth]{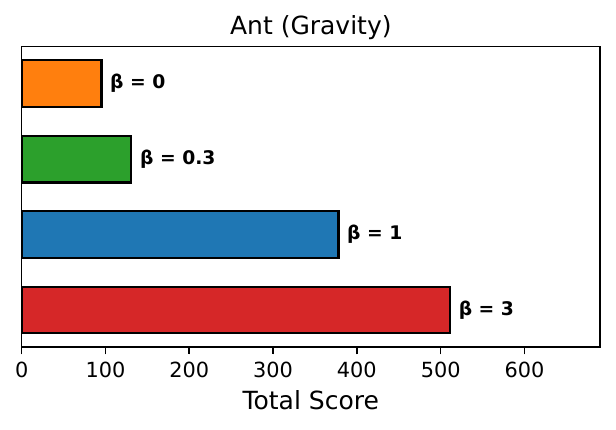}\\[2pt]
    \includegraphics[width=0.24\linewidth]{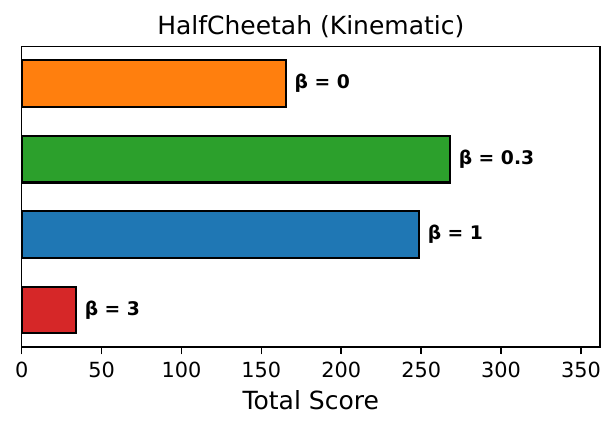}
    \includegraphics[width=0.24\linewidth]{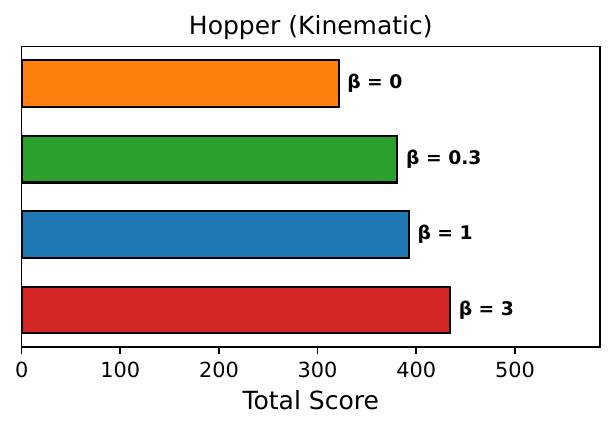}
    \includegraphics[width=0.24\linewidth]{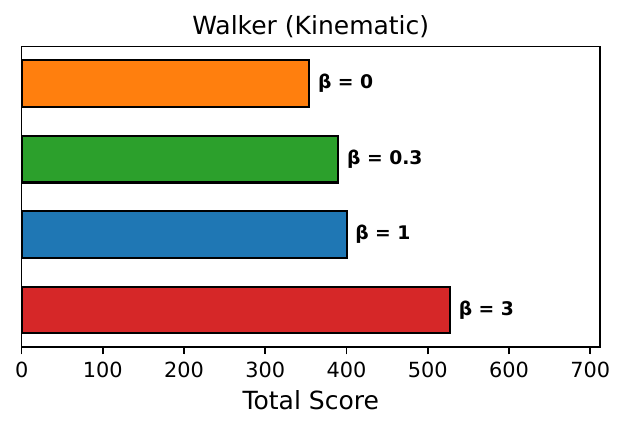}
    \includegraphics[width=0.24\linewidth]{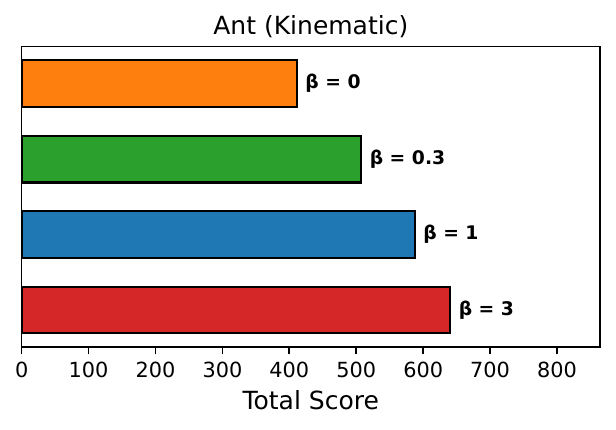}
    \caption{\textbf{Sensitivity of CrossDICE to $\beta$.} Total scores per environment for $\beta \in \{0, 0.3, 1, 3\}$ on Gravity Shift (top) and Kinematic Shift (bottom) tasks.}
    \label{fig:beta_ablation}
\end{figure*}

We study the sensitivity of CrossDICE to the coefficient $\beta$ in
\eqref{eq:actor}, which scales the regularization pulling the learned
policy toward the target-domain behavior model $\piTar$; setting
$\beta=0$ removes the regularizer entirely and reduces policy
extraction to pure advantage-weighted regression. We vary
$\beta\in\{0,0.3,1,3\}$ while keeping all other hyperparameters at
their selected values, and report for each environment the total
normalized score accumulated over its nine source--target dataset
configurations of the main benchmark (cf.\
Table~\ref{tab:app_eval_settings}), separately for the gravity (top) and
kinematic (bottom) shifts. Results are shown in
Figure~\ref{fig:beta_ablation}.

Two patterns emerge. First, $\beta=0$ is never the best choice and can
fail badly: the clearest case is Ant under gravity shift, where
removing the regularizer collapses the total score to roughly a fifth
of the best configuration. This corroborates the discussion in
Appendix~\ref{app:awr_reg}: AWR alone constrains the policy only
toward the \emph{mixture} behavior distribution, so the actor may
still imitate source-domain actions that are poorly supported under
the target dynamics, and an explicit pull toward target-domain
behavior is required. Second, the preferred regularization strength is
strongly task-dependent. Hopper, Walker2d, and Ant benefit from
increasing $\beta$ and attain their best scores at the largest tested
value $\beta=3$ under both shift types, whereas HalfCheetah peaks at
the light setting $\beta=0.3$ and degrades sharply at $\beta=3$ in
both shifts. A plausible explanation is stability: for robots that can
fall and terminate the episode, imposing target-consistent actions
strongly is safe and prevents catastrophic source-action imitation,
while HalfCheetah cannot fall, so aggressively cloning the
5{,}000-transition target behavior over-constrains the policy and
drowns out the advantage signal. 

Overall, no single $\beta$ is uniformly best: moderate-to-strong
regularization is robust for the stability-critical environments,
while HalfCheetah requires a light touch. This heterogeneity justifies
our choice of $\beta$, as described in
Appendix~\ref{app:algo_details}. As a practical tuning tip, we
recommend starting with a large value (e.g., $\beta=3$), which is the
safe choice for stability-critical tasks, and reducing it only when
performance saturates at a low level, a symptom that the
target-behavior regularization is over-constraining the policy.

\subsection{Performance Comparison on Manipulation Tasks}
\label{app:manipulation}

\begin{table}[ht]
\centering
\caption{Performance of CrossDICE and baselines on the Adroit Pen and Door tasks under different shifts (broken-joint and shrink-finger, at medium and hard levels). The source domain uses the expert dataset in all settings; the Tar column denotes the target-domain dataset quality. We report normalized target-domain scores (mean $\pm$ std) over 5 seeds. The best score in each setting is shown in \textbf{bold} and the second-best in \textcolor{blue}{blue}.}
\label{tab:adroit_morphology_shift}
\resizebox{\textwidth}{!}{%
\begin{tabular}{c|c|c|ccccc|c}
\toprule
Env & Type & Tar & BOSA & IQL & DARA & OTDF & MOBODY & CrossDICE \\
\midrule
\multirow{8}{*}{Pen}
 & \multirow{2}{*}{broken-joint medium} & medium & 20.7$\pm$9.4  & 29.2$\pm$7.2  & 22.7$\pm$15.7 & 32.2$\pm$6.2  & \sebest{37.1$\pm$12.4} & \bs{59.7$\pm$11.7} \\
 &                                      & expert & 29.8$\pm$21.5 & \sebest{35.9$\pm$32.5} & 29.9$\pm$23.2 & 28.7$\pm$15.6 & 32.6$\pm$25.2 & \bs{44.3$\pm$10.8} \\
\cmidrule(lr){2-9}
 & \multirow{2}{*}{broken-joint hard}   & medium & 16.0$\pm$12.2 & 19.1$\pm$12.5 & 15.9$\pm$8.3  & 8.8$\pm$11.3  & \bs{33.6$\pm$5.8} & \sebest{26.1$\pm$10.6} \\
 &                                      & expert & 16.5$\pm$13.5 & 23.3$\pm$12.8 & \sebest{27.3$\pm$10.1} & 15.8$\pm$10.3 & 25.2$\pm$13.5 & \bs{30.5$\pm$6.8} \\
\cmidrule(lr){2-9}
 & \multirow{2}{*}{shrink-finger medium}& medium & 7.7$\pm$1.5   & 8.8$\pm$5.4   & 9.5$\pm$10.0  & \sebest{22.9$\pm$13.1} & 10.8$\pm$2.6 & \bs{32.5$\pm$5.7} \\
 &                                      & expert & 17.4$\pm$3.8  & 18.5$\pm$7.7  & 23.6$\pm$13.1 & 15.6$\pm$12.9 & \sebest{26.5$\pm$8.2} & \bs{43.6$\pm$11.4} \\
\cmidrule(lr){2-9}
 & \multirow{2}{*}{shrink-finger hard}  & medium & 14.1$\pm$15.3 & 9.1$\pm$6.5   & 11.2$\pm$7.9  & \sebest{18.4$\pm$2.3} & 7.5$\pm$3.4  & \bs{24.4$\pm$5.7} \\
 &                                      & expert & 14.6$\pm$17.0 & 23.9$\pm$4.9  & \sebest{33.9$\pm$6.2} & 29.7$\pm$9.0 & 15.7$\pm$10.4 & \bs{43.7$\pm$15.0} \\
\midrule
\multirow{8}{*}{Door}
 & \multirow{2}{*}{broken-joint medium} & medium & 26.8$\pm$12.6 & \sebest{37.4$\pm$2.2} & 33.3$\pm$3.5 & 30.3$\pm$9.0 & 31.3$\pm$23.5 & \bs{50.8$\pm$4.1} \\
 &                                      & expert & 55.2$\pm$23.8 & 50.3$\pm$38.2 & 24.4$\pm$15.2 & \sebest{87.3$\pm$2.4} & 70.2$\pm$5.5 & \bs{94.2$\pm$13.7} \\
\cmidrule(lr){2-9}
 & \multirow{2}{*}{broken-joint hard}   & medium & 33.5$\pm$16.7 & \sebest{58.3$\pm$5.6} & 53.8$\pm$10.0 & 51.2$\pm$11.0 & 49.1$\pm$20.7 & \bs{60.2$\pm$6.9} \\
 &                                      & expert & 25.8$\pm$22.5 & 28.8$\pm$15.4 & 50.9$\pm$44.2 & \sebest{80.3$\pm$10.8} & 67.6$\pm$9.3 & \bs{87.4$\pm$4.2} \\
\cmidrule(lr){2-9}
 & \multirow{2}{*}{shrink-finger medium}& medium & 5.1$\pm$8.1   & 1.1$\pm$0.9   & 3.8$\pm$1.3  & \sebest{61.0$\pm$9.8} & 40.0$\pm$4.1 & \bs{65.1$\pm$2.6} \\
 &                                      & expert & 2.2$\pm$3.8   & 2.4$\pm$2.4   & 5.8$\pm$3.9  & \bs{90.4$\pm$12.0} & 67.0$\pm$16.8 & \sebest{79.4$\pm$5.2} \\
\cmidrule(lr){2-9}
 & \multirow{2}{*}{shrink-finger hard}  & medium & 17.3$\pm$0.1  & 23.1$\pm$17.5 & 10.6$\pm$1.0 & \sebest{68.3$\pm$7.2} & 34.1$\pm$20.1 & \bs{70.5$\pm$3.3} \\
 &                                      & expert & 14.8$\pm$8.5  & 8.4$\pm$2.0   & 9.5$\pm$1.0  & \sebest{58.6$\pm$7.4} & 46.4$\pm$30.1 & \bs{65.0$\pm$6.6} \\
\midrule
Total & & & 317.5 & 377.6 & 366.1 & \sebest{699.5} & 594.7 & \bs{877.4} \\
\bottomrule
\end{tabular}%
}
\end{table}

To examine whether CrossDICE extends beyond locomotion, we evaluate it
on the dexterous-manipulation domain of ODRL \citep{lyu2024odrl},
which controls a 24-DoF Adroit shadow hand on the \emph{Pen} and
\emph{Door} tasks, a substantially harder regime than MuJoCo
locomotion due to the high-dimensional state--action space and
fine-grained contact dynamics. ODRL modifies the robotic hand, not the
manipulated object, through two shift types. The \emph{broken-joint}
(kinematic) shift restricts the rotation ranges of all joints in the
index finger and thumb to $1/4$ (medium level) and $1/8$ (hard level)
of their source-domain ranges, which severely impairs grasping. The
\emph{shrink-finger} (morphology) shift scales the proximal,
intermediate, and distal phalanges of the index, middle, ring, and
little fingers to $1/4$ (medium) and $1/8$ (hard) of their
source-domain sizes, leaving the thumb unchanged. Following the
protocol of Appendix~\ref{app:exp_setup}, the source domain provides
the expert-quality dataset in all settings, while the target domain
provides a 5{,}000-transition dataset of medium or expert quality
(ODRL collects the Adroit medium data with DARC, reaching roughly
one-third to one-half of expert performance). Crossing the two tasks,
two shift types, two shift levels, and two target qualities yields 16
evaluation settings.

Table~\ref{tab:adroit_morphology_shift} reports the results. CrossDICE
attains the best score in 14 of the 16 settings and the second-best
score in the remaining two, and its total of 877.4 exceeds the
strongest baseline, OTDF, by roughly 25\%. Three observations stand
out. First, methods that consume source data with only a reward
penalty or a support constraint (DARA, BOSA) and the target-agnostic
IQL collapse on the Door shrink-finger settings (scores below 25,
often below 6), whereas the methods that explicitly select or reweight
source transitions (OTDF, CrossDICE) remain effective---under severe
morphology mismatch, most source transitions are incompatible with the
target hand, and treating them uniformly is fatal. CrossDICE's soft,
objective-derived corrections outperform OTDF's hard filtering in
nearly every setting, indicating that down-weighted source samples
still carry useful signal even in this regime. Second, the model-based
MOBODY trails the top two methods overall, consistent with the
observation in ODRL that learning accurate dynamics models is
difficult for dexterous manipulation; CrossDICE requires only two
domain classifiers, which remain estimable in the 24-DoF hand's
state--action space. Third, the advantage of CrossDICE is stable
across both target-dataset qualities and both shift levels, mirroring
its behavior on locomotion and suggesting that the corrections degrade
gracefully as the domain gap widens.

\subsection{Results on kinematic shift}
Table~\ref{tab:kinematic_shift} evaluates policy adaptation when the
target agent has modified joint constraints. CrossDICE achieves the
best or tied-best score in 26 out of 36 settings and ranks within the
top two in 29 settings. Its aggregate score of 1870.2 improves over
the strongest baseline, MOBODY, with a total score of 1557.4, by
20.1\%. CrossDICE also outperforms IQL by 56.8\% in terms
of aggregate score. CrossDICE performs particularly well on HalfCheetah, Walker2d, and
Ant, obtaining the best or tied-best result in 22 of the corresponding
27 settings. The improvements on Ant are especially consistent across
all source and target dataset qualities.

\begin{table*}[htbp]
\centering
\caption{\textbf{Performance comparison on Kinematic Shift tasks.}  Abbrev.: Half=HalfCheetah, Hopp=Hopper, Walk=Walker2d, Ant=Ant; m=medium, mr=medium-replay, me=medium-expert, e=expert. Source/Target denote the source- and target-domain datasets. All scores are normalized and averaged over 5 seeds (mean$\pm$std); the best result in each row is shown in \textbf{bold}.}
\label{tab:kinematic_shift}
\resizebox{0.7\textwidth}{!}{%
\begin{tabular}{ll|ccccccc|c}
\toprule
Source & Target & IQL & DARA & BOSA & SRPO & IGDF & OTDF & MOBODY & CrossDICE \\
\midrule
Half-m  & m   & 12.3$\pm$1.2 & 10.6$\pm$1.2 & 8.3$\pm$1.2  & 16.8$\pm$4.2 & 23.6$\pm$5.7 & 40.2$\pm$0.0 & \textbf{40.5$\pm$0.2} & \textbf{40.5$\pm$0.3} \\
Half-m  & me  & 10.8$\pm$1.9 & 12.9$\pm$2.8 & 8.7$\pm$1.3  & 10.3$\pm$2.7 & 9.8$\pm$2.4  & 10.1$\pm$4.0 & 17.7$\pm$3.7 & \textbf{38.1$\pm$0.8} \\
Half-m  & e   & 12.6$\pm$1.7 & 12.1$\pm$1.0 & 10.8$\pm$1.7 & 12.2$\pm$0.9 & \textbf{12.8$\pm$0.7} & 8.7$\pm$2.0 & 5.0$\pm$2.6 & 11.9$\pm$0.8 \\
Half-mr & m   & 10.0$\pm$5.4 & 11.5$\pm$4.9 & 7.5$\pm$3.1  & 10.2$\pm$3.7 & 11.6$\pm$4.6 & 37.8$\pm$2.1 & \textbf{39.7$\pm$2.1} & \textbf{39.7$\pm$0.4} \\
Half-mr & me  & 6.5$\pm$3.1  & 9.2$\pm$4.7  & 6.6$\pm$1.7  & 9.5$\pm$1.8  & 8.6$\pm$2.3  & 9.7$\pm$2.0  & 24.4$\pm$10.0 & \textbf{30.4$\pm$2.6} \\
Half-mr & e   & 13.6$\pm$1.4 & 14.8$\pm$2.0 & 10.4$\pm$4.9 & 14.8$\pm$2.2 & 13.9$\pm$2.2 & 7.2$\pm$1.4  & 15.3$\pm$4.4 & \textbf{18.5$\pm$4.1} \\
Half-me & m   & 21.8$\pm$6.5 & 25.9$\pm$7.4 & 30.0$\pm$4.3 & 17.2$\pm$3.3 & 21.9$\pm$6.5 & 30.7$\pm$9.6 & 36.1$\pm$7.0 & \textbf{41.1$\pm$0.6} \\
Half-me & me  & 7.6$\pm$1.4  & 9.5$\pm$4.2  & 6.8$\pm$2.9  & 9.6$\pm$2.4  & 8.9$\pm$3.3  & 10.9$\pm$4.2 & 36.8$\pm$1.8 & \textbf{40.7$\pm$0.3} \\
Half-me & e   & 9.1$\pm$2.4  & 10.4$\pm$1.3 & 4.9$\pm$3.2  & \textbf{11.2$\pm$1.0} & 10.7$\pm$1.4 & 3.2$\pm$0.6 & 4.0$\pm$2.1 & 7.2$\pm$3.0 \\
\midrule
Hopp-m  & m   & 58.7$\pm$8.4  & 43.9$\pm$15.2 & 12.3$\pm$6.6  & 65.4$\pm$1.5  & 65.3$\pm$1.4  & 65.6$\pm$1.9  & 64.9$\pm$2.9 & \textbf{68.3$\pm$3.2} \\
Hopp-m  & me  & 68.5$\pm$12.4 & 55.4$\pm$16.9 & 15.6$\pm$10.8 & 43.9$\pm$30.8 & 51.1$\pm$18.5 & 55.4$\pm$25.1 & 57.1$\pm$20.8 & \textbf{74.4$\pm$6.0} \\
Hopp-m  & e   & 79.9$\pm$35.5 & 83.7$\pm$19.6 & 14.8$\pm$5.5  & 53.1$\pm$39.8 & 87.4$\pm$25.4 & 35.0$\pm$19.4 & \textbf{93.5$\pm$11.7} & 33.0$\pm$4.5 \\
Hopp-mr & m   & 36.0$\pm$0.1  & 39.4$\pm$7.2  & 3.2$\pm$2.6   & 36.1$\pm$0.2  & 35.9$\pm$2.4  & 35.5$\pm$12.2 & 35.5$\pm$1.0 & \textbf{65.6$\pm$2.4} \\
Hopp-mr & me  & 36.1$\pm$0.1  & 34.1$\pm$3.6  & 4.4$\pm$2.8   & 36.0$\pm$0.1  & 36.1$\pm$0.1  & \textbf{47.5$\pm$14.6} & 36.1$\pm$0.0 & 27.8$\pm$7.3 \\
Hopp-mr & e   & 36.0$\pm$0.1  & 36.1$\pm$0.2  & 3.7$\pm$2.5   & 36.1$\pm$0.1  & 36.1$\pm$0.3  & \textbf{49.9$\pm$30.5} & 37.9$\pm$2.8 & 32.2$\pm$3.4 \\
Hopp-me & m   & 66.0$\pm$0.5  & 61.1$\pm$4.0  & 35.0$\pm$20.1 & 64.6$\pm$2.6  & 65.2$\pm$1.5  & 65.3$\pm$2.4  & 62.9$\pm$5.0 & \textbf{67.0$\pm$2.7} \\
Hopp-me & me  & 45.1$\pm$15.7 & 61.9$\pm$16.9 & 13.9$\pm$4.9  & 54.7$\pm$17.0 & \textbf{62.9$\pm$15.6} & 38.6$\pm$15.9 & 59.6$\pm$39.0 & 38.5$\pm$4.6 \\
Hopp-me & e   & 44.9$\pm$19.8 & \textbf{84.2$\pm$21.1} & 12.0$\pm$4.3 & 57.6$\pm$40.6 & 52.8$\pm$39.7 & 29.9$\pm$11.3 & 21.2$\pm$9.7 & 27.5$\pm$3.4 \\
\midrule
Walk-m  & m   & 34.3$\pm$9.8  & 35.2$\pm$22.5 & 14.3$\pm$11.2 & 39.0$\pm$6.7  & 41.9$\pm$11.2 & 49.6$\pm$18.0 & 62.3$\pm$4.1  & \textbf{69.4$\pm$1.4} \\
Walk-m  & me  & 30.2$\pm$12.5 & \textbf{51.9$\pm$11.5} & 13.6$\pm$7.7 & 38.6$\pm$6.5 & 42.3$\pm$19.3 & 43.5$\pm$16.4 & 37.1$\pm$11.8 & 46.3$\pm$2.7 \\
Walk-m  & e   & 56.4$\pm$18.2 & 40.7$\pm$14.4 & 15.3$\pm$2.5  & 57.3$\pm$12.2 & 60.4$\pm$17.5 & 46.7$\pm$13.6 & 60.3$\pm$4.8  & \textbf{72.4$\pm$16.1} \\
Walk-mr & m   & 11.5$\pm$7.1  & 12.5$\pm$4.3  & 1.9$\pm$2.1   & 14.3$\pm$3.1  & 22.2$\pm$5.2  & 49.7$\pm$9.7  & 27.2$\pm$13.7 & \textbf{63.5$\pm$4.9} \\
Walk-mr & me  & 9.7$\pm$3.8   & 11.2$\pm$5.0  & 4.6$\pm$3.0   & 4.2$\pm$5.1   & 7.6$\pm$4.9   & \textbf{55.9$\pm$17.1} & 29.4$\pm$3.8 & 36.8$\pm$9.0 \\
Walk-mr & e   & 7.7$\pm$4.8   & 7.4$\pm$2.4   & 3.6$\pm$1.5   & 13.2$\pm$8.5  & 7.5$\pm$2.1   & 51.9$\pm$7.9  & 33.5$\pm$3.9  & \textbf{59.2$\pm$18.2} \\
Walk-me & m   & 41.8$\pm$8.8  & 38.1$\pm$14.4 & 21.4$\pm$8.3  & 36.9$\pm$4.3  & 41.2$\pm$13.0 & 44.6$\pm$6.0  & 51.3$\pm$11.9 & \textbf{58.0$\pm$5.1} \\
Walk-me & me  & 22.2$\pm$8.7  & 23.6$\pm$8.1  & 15.9$\pm$4.1  & 23.2$\pm$7.9  & 28.1$\pm$4.0  & 16.5$\pm$7.2  & 30.4$\pm$8.4  & \textbf{37.7$\pm$5.2} \\
Walk-me & e   & 26.3$\pm$10.4 & 36.0$\pm$9.2  & 18.5$\pm$3.6  & 40.9$\pm$9.6  & 46.2$\pm$19.4 & 42.4$\pm$9.1  & 42.3$\pm$4.7  & \textbf{84.2$\pm$9.4} \\
\midrule
Ant-m   & m   & 50.0$\pm$5.6  & 42.3$\pm$7.6  & 20.9$\pm$2.6  & 50.5$\pm$6.7  & 54.5$\pm$1.3  & 55.4$\pm$0.0  & 56.7$\pm$2.5  & \textbf{58.7$\pm$1.7} \\
Ant-m   & me  & 57.8$\pm$7.2  & 54.1$\pm$3.8  & 31.7$\pm$7.0  & 54.9$\pm$1.3  & 54.5$\pm$4.6  & \textbf{60.7$\pm$3.6} & 56.9$\pm$5.6 & 59.3$\pm$1.7 \\
Ant-m   & e   & 59.6$\pm$18.5 & 54.2$\pm$11.3 & 45.4$\pm$8.6  & 45.5$\pm$9.3  & 49.4$\pm$14.6 & 90.4$\pm$4.8  & 87.7$\pm$7.5  & \textbf{94.5$\pm$4.9} \\
Ant-mr  & m   & 43.7$\pm$4.6  & 42.0$\pm$5.4  & 19.0$\pm$1.8  & 45.3$\pm$5.1  & 41.4$\pm$5.0  & 52.8$\pm$4.4  & 32.6$\pm$8.2  & \textbf{59.1$\pm$0.9} \\
Ant-mr  & me  & 36.5$\pm$5.9  & 36.0$\pm$6.7  & 19.1$\pm$1.6  & 36.2$\pm$6.6  & 37.2$\pm$4.7  & 54.2$\pm$5.2  & 50.4$\pm$5.3  & \textbf{62.3$\pm$1.9} \\
Ant-mr  & e   & 24.4$\pm$4.8  & 22.1$\pm$0.4  & 19.5$\pm$0.8  & 27.1$\pm$3.7  & 24.3$\pm$2.8  & 74.7$\pm$10.5 & 58.9$\pm$28.3 & \textbf{92.1$\pm$5.9} \\
Ant-me  & m   & 49.5$\pm$4.1  & 44.7$\pm$4.3  & 19.0$\pm$8.0  & 41.3$\pm$8.1  & 41.8$\pm$8.8  & 50.2$\pm$4.3  & 56.4$\pm$3.9  & \textbf{57.5$\pm$5.4} \\
Ant-me  & me  & 37.2$\pm$2.0  & 33.3$\pm$7.0  & 6.4$\pm$2.5   & 32.8$\pm$8.0  & 41.5$\pm$4.9  & 48.8$\pm$2.7  & 47.9$\pm$3.6  & \textbf{59.8$\pm$6.4} \\
Ant-me  & e   & 18.7$\pm$8.1  & 17.8$\pm$23.6 & 14.5$\pm$9.0  & 35.2$\pm$15.5 & 14.4$\pm$22.9 & 78.4$\pm$12.2 & 47.9$\pm$28.4 & \textbf{97.0$\pm$0.3} \\
\midrule
Total Score & & 1193.0 & 1219.8 & 513.5 & 1195.7 & 1271.0 & 1547.6 & 1557.4 & \textbf{1870.2} \\
\bottomrule
\end{tabular}%
}
\end{table*}